\documentclass[twoside,12pt]{article}

\usepackage[nohyperref,preprint]{jmlr2e}

\usepackage{amsmath}
\usepackage{multirow}
\usepackage{algorithm}
\usepackage{booktabs}
\usepackage{amssymb,bm}
\usepackage{float}
\usepackage{lastpage}
\usepackage{xcolor}
\usepackage{hyperref}
\numberwithin{equation}{section}

\ShortHeadings{Optimal subsampling for single-index models}
{ Mingqiu Wang and Rong Jiang and Keming Yu}
\firstpageno{1}

\newcommand{\bg}{\boldsymbol{\gamma}}
\newcommand{\bSigma}{\boldsymbol{\Sigma}}
\newcommand{\hbg}{\hat{\boldsymbol{\gamma}}}
\newcommand{\tbg}{\tilde{\boldsymbol{\gamma}}}
\newcommand{\bbg}{\bar{\boldsymbol{\gamma}}}

\newcommand{\bv}{\boldsymbol{\mathbf{v}}}
\newcommand{\bM}{\mathbf{M}}
\newcommand{\bS}{\mathbf{S}}
\newcommand{\mR}{\mathbb{R}}
\newcommand{\mF}{\mathcal{F}}
\newcommand{\bx}{\mathbf{x}}

\newcommand{\tbx}{\tilde{\mathbf{x}}}

\newcommand{\tY}{\tilde{Y}}
\newcommand{\hgf}{\hat{g}}

\def\rmT{\top}

\begin{document}

\title{Optimal subsampling with variable selection for single-index models}

\author{\name Mingqiu Wang \email mqwang@qfnu.edu.cn \\
       \addr School of Statistics and Data Science\\ Qufu Normal University\\
       Qufu, Shandong 273165, China
        \AND
       \name Rong Jiang* \email jiangrong@suibe.edu.cn\\
       \addr School of Statistics and Data Science\\ Shanghai University of International Business and Economics\\
       Shanghai 201620, China
              \AND
       \name Keming Yu* \email keming.yu@brunel.ac.uk \\
       \addr Department of Mathematical Sciences, Brunel University of London\\ Kingston Lane, Uxbridge UB8 3PH, UK\\
       \\
       *: Corresponding author
       }

\maketitle
\thispagestyle{plain}

\begin{abstract}
In the era of big data, the rapid proliferation of massive datasets has significantly propelled the advancement of generative artificial intelligence. However, training large-scale models entails substantial computational costs and resource consumption. Thus, reducing the computational burden while maintaining model accuracy has emerged as a critical research topic. Optimal subsampling provides a promising solution by selecting the most informative data subsets based on statistical criteria derived from the model, thereby lowering the training data volume and computational demand without compromising estimation precision. Moreover, as data volume grows and application scenarios become more complex, high-dimensional and nonlinear relationships frequently arise. To effectively handle such data, this paper proposes an optimal subsampling method built upon a single-index model combined with variable selection techniques. We establish rigorous theoretical properties for the proposed method and provide two optimal sampling probability designs. Extensive simulation experiments and a real-world case study demonstrate the effectiveness of our approach.
\end{abstract}


\section{Introduction}
\label{sec1}
\noindent
Massive data sets are now routinely collected in science and industry, and fitting even moderately complex models to all available observations can be computationally prohibitive. Subsampling addresses this problem by fitting the model to a small subset of the data. Optimal subsampling goes one step further and draws observations with data-dependent probabilities that are chosen to minimize the asymptotic variance of the resulting estimator, so that a subsample of size retains as much information about the target parameter as possible.

A large literature has developed subsampling schemes for various modeling scenarios. The origins of optimal subsampling trace back to leverage-based methods for linear regression. \citet{Drineas2006, Drineas2011} showed that sampling with probabilities proportional to statistical leverage scores yields provably accurate approximations to the full-data ordinary least squares solution. \citet{Ma2015} used normalized leverage scores of the covariate matrix as non-uniform subsampling probabilities. \citet{Wang2018} proposed a logistic regression subsampling framework that uses pilot estimates to approximate optimal probabilities, minimizing the asymptotic variance of the subsampled maximum likelihood estimator under the A-criterion. Subsequent extensions to other optimality criteria and more complex models include \citet{Wang2020, Yu2021, Yu2022, Yu2025, YuWangAi2025, Ju2025, Shan2025, Sun2026, Wang2026}.

All of the aforementioned studies are based on parametric models. Subsampling for parametric models with many covariates has been studied by \citet{Li2024, WangWangZhang2024, Shan2025}, and subsampling for nonparametric additive models by \citet{ZhangWang2024, LiZhangMeng2024}. Additive models estimate one univariate function for each covariate and do not capture interactions among covariates. The single-index model \citep{JiangYu2023} instead summarizes the covariates by a single linear projection and estimates one univariate link function, so that the nonparametric component remains one-dimensional regardless of the number of covariates, while the index coefficients remain interpretable.
We therefore focus on the single-index model of the form
\begin{equation}\label{model}
 {Y} = g_0(\mathbf{x}^\top \boldsymbol{\gamma}_{0,1}) + \varepsilon,
\end{equation}
where ${Y}$ is a univariate response, $\mathbf{x}$ is a $p$-dimensional covariate vector, and $\varepsilon$ is the random error vector satisfying $E(\varepsilon \mid \bx) = 0$ and $\mathrm{Var}(\varepsilon \mid \bx) < \infty$. This model captures scenarios where the response depends on a one-dimensional projection of the inputs through an unknown link function $g_0: \mathbb{R} \to \mathbb{R}$, with $\boldsymbol{\gamma}_{0,1}$ being an unknown parameter vector. This formulation offers two key advantages: it makes only weak assumptions on the link function $g_{0}$, thereby providing robustness against misspecification, and it mitigates the curse of dimensionality by reducing the effective dimension to one.

For identifiability, we adopt the standard ``remove-one-component'' normalization by setting $\boldsymbol{\gamma}_{0,1} = (1, \boldsymbol{\gamma}_0^\top)^\top$ with $\boldsymbol{\gamma}_0=(\gamma_{01},\ldots,\gamma_{0d})^\top \in \mathbb{R}^d$ and $d=p-1$, following \citet{Ichimura1993, Jiang2023}. In model \eqref{model}, the primary parameter of interest is $\boldsymbol{\gamma}_{0,1}$, as it characterizes the explicit relationship between the response and the covariates. Various estimation strategies have been proposed in the literature, including \citet{Xia2002, Zhu2006, WangXue2010, WuYu2010, LiLiang2025, Liu2026}, and variable selection for single-index models has been studied by \citet{WangYin2008, Peng2011, ZengHe2012, WangWu2013}, among others.

In ultra-large-scale data settings, besides subsampling, divide-and-conquer and online learning approaches are also viable alternatives. Notably, \citet{JiangYu2020, Jiang2023} and \citet{LiYang2025} developed divide-and-conquer methods for single-index models, while \citet{r10} explored inference for high-dimensional single-index models with streaming data. Divide-and-conquer methods use all $n$ observations and are therefore preferable when the computational budget allows the full data to be processed, possibly in parallel. Subsampling targets the complementary situation in which the full data can only be scanned a few times or the available memory only accommodates a small subset: it keeps the cost of each fitting step controlled by the subsample size, is straightforward to implement, and can focus on informative observations through non-uniform sampling.

Optimal subsampling for single-index-type models has received some recent attention. \citet{Smithson2024} derived A-optimal sampling distributions for penalized spline single-index models and allowed the numbers of index and spline parameters to grow slowly with the subsample size, and \citet{Jia2026} developed optimal subsampling for two sufficient dimension reduction estimators. Neither of these works addresses variable selection. For sparse parametric models, \citet{WangWangZhang2024} combined optimal sampling with an inverse-probability-weighted adaptive LASSO for rare-events logistic regression, and \citet{Capanu2025} and \citet{Chasiotis2024} studied two-stage procedures in which variables are selected before or together with the subsample. In our setting, the link function is unknown and must be estimated from a non-uniform subsample, and the optimal probabilities depend on the derivative of the link function rather than on a parametric score.

A natural question is what is gained by combining optimal subsampling with variable selection, beyond applying an existing adaptive LASSO procedure to an informative subsample. Our answer has three parts. First, the subsample is drawn with response-dependent probabilities and is therefore not a random sample from the population, so the oracle results for penalized single-index estimators \citep{Peng2011, WangWu2013} do not apply to it directly, and the nonparametric components have to be estimated by weighted smoothing on the subsample itself. We establish the oracle property in this setting (Theorem~3.1). Second, the sparsity structure changes the design problem. The sampling probabilities target estimation of the active coefficients. Third, the full-data scoring pass uses only the response, the first covariate, and the covariates selected by the pilot.

The main contributions of this paper are as follows.

First, we propose a two-step subsampling procedure for sparse single-index models. A uniform pilot subsample is used to estimate the index, the active set and the nonparametric quantities that enter the optimal sampling probabilities. The final estimator is computed from the second-step subsample, on which the link function and its derivative are estimated by inverse-probability-weighted local polynomial smoothing and the index coefficients by an adaptive LASSO applied to a locally linearized criterion. No smoothing on the full data is required.

Second, we establish the theoretical properties of the procedure under fixed-dimensional asymptotics. For a general bounded sampling function, the subsample estimator of the index coefficients is selection consistent and asymptotically normal, and the subsample link-function estimator is asymptotically normal. We derive A- and L-optimal sampling functions for estimation of the active coefficients. We also show that using a pilot estimate of the regularized sampling function yields the same limiting distribution for the final index-coefficient estimator as using the known function.

The remainder of this paper is organized as follows. Section 2 presents the full-data estimation procedure for the single-index model, including local polynomial smoothing and adaptive LASSO penalization. Section 3 introduces the subsampling-based estimator, establishes its asymptotic properties, and presents the optimal sampling designs and the two-step algorithm. Section 4 reports simulation studies and the analysis of the Beijing air-quality data. Section 5 discusses the scope of the results and directions for further research. All technical proofs are provided in the Appendix.

\section{Full Data Estimation}
We consider the single-index model (\ref{model}) with the sparsity of the parameter vector. Let $\Lambda$ be the index set of nonzero coefficients, that is $\Lambda=\{1\leq j\leq d: \gamma_{0,j}\neq 0\}$.
For a vector $\bv=(v_1,\ldots,v_d)^\rmT$, define its support as
$\operatorname{supp}(\bv)=\{j\in\{1,\ldots,d\}:v_j\neq0\}$,
and denote $\bv_{\Lambda}=(v_j,j\in\Lambda)^{\rmT}$. For a matrix $
\bM=(m_{jk})\in \mR^{d\times d}$, denote $\bM_{\Lambda\Lambda}=(m_{jk}, j\in\Lambda,k\in\Lambda)$.

Let $\{\bx_{i},Y_{i}\}_{i=1}^{n}$ be an independent and identically distributed (i.i.d.)
 sample from $(\bx, Y)$ in model (\ref{model}).
 We employ the local polynomial smoothing
\citep{Fan1996} to obtain estimators of the link function $g$
 and its derivative $g'$, which will be used for estimating $\bg_{0,1}$.
 For given ${\bf x}$ and a fixed $\bm{\gamma}_1=(1,\bm{\gamma}^{\top})^{\top}$, where $\bm{\gamma}$ is a $d$-dimensional vector, the local linear smoother aims at minimizing the weighted sum of squares:
\begin{equation}\label{localestimation}
(\hat{a},\hat{b})=\arg\min_{(a,b)}\sum_{i=1}^{n}\left\{Y_{i}-a-b(\bx_{i}-\bx)^\rmT \bm{\gamma}_1\right\}^2
K_h\left\{(\bx_{i}-\bx)^\rmT \bm{\gamma}_1\right\},
\end{equation}
 where $K_h(\cdot)=K(\cdot/h)/h$, $K(\cdot)$ is the kernel function and $h$ is the
bandwidth. From \eqref{localestimation}, we can obtain:
\begin{equation}\label{hatgf}
\hat{g}({\bf x}^{\top}{\bf\bm{\gamma}}_1) =\hat{a}=\frac{A_{2,0}A_{0,1} - A_{1,0}A_{1,1}}{A_{0,0}A_{2,0} - A^2_{1,0}},
\end{equation}
where $u=\bx^{\rmT}\bm{\gamma}_1$ and
$A_{\ell,s}=A_{\ell,s}(u,\bm{\gamma}_1)
=\sum_{i=1}^{n}(\bx_i^{\rmT}\bm{\gamma}_1-u)^\ell
Y_i^sK_h(\bx_i^{\rmT}\bm{\gamma}_1-u)$,
for $\ell=0,1,2$ and $s=0,1$.
To enhance the computing speed when handling large-scale data, a local linear approximation of $g({\bf x}^{\top}{\bf\bm{\gamma}}_1)$
 around an initial estimator $\hbg^{0}_1=(1, \hbg^{0\top})^\rmT$ for given ${\bf x}$ yields:
\begin{equation}
\begin{split}
\hat{g}\left({\bf x}^{\top}{\bf\bm{\gamma}}_1\right)&\approx \hat{g}\left({\bf x}^{\top}\hat{{\bf\bm{\gamma}}}^{0}_1\right)+\hat{g}'\left({\bf x}^{\top}\hat{{\bf\bm{\gamma}}}_1^{0}\right){\bf x}^{\top}\left({\bf\bm{\gamma}}_1-\hat{{\bf\bm{\gamma}}}^{0}_1\right)\\
&=\hat{g}\left({\bf x}^{\top}\hat{{\bf\bm{\gamma}}}^{0}_1\right)+\hat{g}'\left({\bf x}^{\top}\hat{{\bf\bm{\gamma}}}_1^{0}\right){\bf x}_{-1}^{\top}\left({\bf\bm{\gamma}}-\hat{{\bf\bm{\gamma}}}^{0}\right),
\end{split}
\end{equation}
where $\bx_{i,-1}$ is the $d$-dimensional vector consisting of coordinates $2,\ldots,p$ of $\bx_{i}$.

Equations \eqref{localestimation} and \eqref{hatgf} use the intercept of a local linear fit to estimate \(g_0\) in \eqref{model}. Although its slope $\hat{b}$ in \eqref{localestimation} can estimate \(g_0'\), the leading bias may involve the design density of \(\bx^\rmT\bm{\gamma}_1\). Local quadratic regression removes this term \citep{Fan1996}. Accordingly, we use local quadratic regression to estimate \(g_0'\) in the feasible subsampling probabilities \eqref{piLt} and \eqref{piAt}, which depend on \(\hat g'\). We retain the local linear estimator for \(g_0\), as it provides the closed-form estimator used in the subsequent algorithm and analysis.
For a given $\bx$ and $\bm{\gamma}_1$, let
$u=\bx^\rmT\bm{\gamma}_1$. The local quadratic coefficients are
defined by
\begin{equation*}
(\tilde{a},\tilde{b},\tilde{c})=\arg\min_{(a,b,c)}\sum_{i=1}^{n}\left[Y_{i}-a-b(\bx_{i}-\bx)^\rmT \bm{\gamma}_1-c\{(\bx_{i}-\bx)^\rmT \bm{\gamma}_1\}^2
\right]^2
K_{h_1}\left\{(\bx_{i}-\bx)^\rmT \bm{\gamma}_1\right\}.
\end{equation*}
The resulting derivative estimator is
\begin{eqnarray}\label{hatgdf}
\hgf'(\bx^\rmT\bm{\gamma}_{1})&=\tilde{b}=&
\left[(\bar{A}_{2,1}\bar{A}_{0,0}-\bar{A}_{0,1}\bar{A}_{2,0})(\bar{A}_{0,0}\bar{A}_{3,0}-\bar{A}_{1,0}\bar{A}_{2,0})\right.\nonumber\\
&&-\left.(\bar{A}_{0,0}\bar{A}_{4,0}-\bar{A}_{2,0}^2)(\bar{A}_{1,1}\bar{A}_{0,0}-\bar{A}_{0,1}\bar{A}_{1,0})\right]/\left[(\bar{A}_{0,0}\bar{A}_{3,0}-\bar{A}_{1,0}\bar{A}_{2,0})^2\right.\nonumber\\
&&-\left.(\bar{A}_{0,0}\bar{A}_{2,0}-\bar{A}_{1,0}^2)(\bar{A}_{0,0}\bar{A}_{4,0}-\bar{A}_{2,0}^2)\right],
\end{eqnarray}
where $\bar{A}_{l,s}=\sum_{i=1}^{n}\left( \bx_{i}^\rmT \bm{\gamma}_1-\bx^\rmT\bm{\gamma}_{1}\right)^l Y_i^s K_{h_1}\left(\bx_{i}^\rmT \bm{\gamma}_1-\bx^\rmT\bm{\gamma}_{1}\right)$, for $l=0,1,2,3,4$ and $s=0,1$.

Based on equations \eqref{localestimation}--\eqref{hatgdf}, the estimator of $\bg$ is obtained
 by minimizing the following least squares function:
\begin{equation*}
\begin{split}
\hbg &= \arg\min_{\bg}\sum_{i=1}^n\left\{
Y_{i}-\hgf\left(\bx_{i}^\rmT \bm{\gamma}_1\right)\right\}^2\\
&=
\arg\min_{\bg}\sum_{i=1}^n\left\{
Y_{i}-\hgf\left(\bx_{i}^\rmT \hbg^{0}_1\right)-\hgf'\left(\bx_{i}^\rmT \hbg_1^{0}\right)\bx_{i,-1}^\rmT\left(\bg-\hbg^{0}\right)\right\}^2.
\end{split}
\end{equation*}

The preceding least squares criterion does not explicitly account
for the sparse structure of the index coefficient vector. Retaining
irrelevant covariates may increase estimation variability and make
the fitted model more difficult to interpret. To estimate the index
coefficients and identify relevant covariates simultaneously, we
incorporate an adaptive LASSO penalty into the locally linearized
least squares criterion. Specifically, the adaptive LASSO estimator
for model \eqref{model} is defined as
\begin{equation}\label{alasso}
	\begin{split}
		\tbg=\arg\min_{\bg}\left[
		\sum_{i=1}^n\left\{
		Y_i-\hgf\left(\bx_i^\rmT\hbg_1^0\right)
		-\hgf'\left(\bx_i^\rmT\hbg_1^0\right)
		\bx_{i,-1}^\rmT\left(\bg-\hbg^0\right)
		\right\}^2
		+\lambda\|\mathbf D\bg\|_1
		\right],
	\end{split}
\end{equation}
where $\lambda\geq0$ controls the penalty strength and
$\mathbf D=\operatorname{diag}(v_1,\ldots,v_d)$ contains positive
adaptive weights. The penalty
$\lambda\|\mathbf D\bg\|_1=\lambda\sum_{j=1}^dv_j|\gamma_j|$
acts on the $d$ free coefficients; the first component of $\bg_1$
is fixed at one and is not penalized. Following \citet{Zou2006},
we take $v_j=|\hat{\gamma}_j|^{-1}$, $j=1,\ldots,d$, so smaller
initial magnitudes receive stronger shrinkage.
Write $\tbg_1=(1,\tbg^{\rmT})^{\rmT}$ for the augmented estimate.
We select the tuning parameter $\lambda$
using the Bayesian information criterion (BIC):
\begin{equation*}
\begin{split}
 \text{BIC}(\lambda)=\log \left[n^{-1}\sum_{i=1}^{n}\left\{Y_{i}-\hgf(\bx_{i}^\rmT
\tbg_1)\right\}^2\right]+\frac{\log n}{n}df(\lambda),
 \end{split}
\end{equation*}
 where $df(\lambda)$ is the total number of nonzero coefficients in $\tbg$.
We can select $\hat{\lambda}=\arg\min_{\lambda}\text{BIC}(\lambda)$.

Finally, based on equation \eqref{hatgf}, for given $\bx$, we can obtain $\hgf(\bx^\rmT
\tbg_1)$. In addition, the large-sample statistical properties of $\tbg$ and $\hgf(\bx^\rmT
\tbg_1)$ can be found in Theorem 1 of \citet{WangWu2013}. The aforementioned process of estimating $\bg_1$ is summarized in Algorithm \ref{alg1}.

\begin{algorithm}
\caption{Computation of the adaptive LASSO penalized estimator for \eqref{alasso}}\label{alg1}
{\bf Input:}  Data $(\bx_{i}, Y_i)$, initial estimate $\hbg^{0}_1$.

{\bf Iterate:} For $t=0, 1, \ldots$, do the following steps until convergence.
\begin{itemize}
\item Compute $\hgf\left(\bx_{i}^\rmT \hbg^{t}_1\right)$ and $\hgf'\left(\bx_{i}^\rmT \hbg_1^{t}\right)$ based on (\ref{hatgf}) and (\ref{hatgdf}).
\item For $i=1,\ldots, n$, let $\tilde{Y}_i^t = Y_i - \hgf\left(\bx_{i}^\rmT \hbg^{t}_1\right) + \hgf' \left(\bx_{i}^\rmT \hbg^{t}_1\right)\bx_{i,-1}^\rmT \hbg^{t}$ and
 $\widetilde\bx_{i,-1}^t = \hgf'\left(\bx_{i}^\rmT \hbg_1^{t}\right)\bx_{i,-1}$.
 \item Update $\hbg^{t+1}$ by minimizing
 $$ \sum_{i=1}^n\left(
\tilde{Y}_i^t-\widetilde\bx_{i,-1}^{t\rmT} \bg \right)^2
+\lambda\sum_{j=1}^{d}v_j|\gamma_{j}|.
$$
Set $\hbg^{t+1}_1=(1,(\hbg^{t+1})^{\rmT})^{\rmT}$.
\end{itemize}
{\bf Output:} $\tbg_1=\hbg^{t+1}_1$, with $\tbg=\hbg^{t+1}$.
\end{algorithm}

For a fixed number $T$ of outer iterations, Algorithm~\ref{alg1}
costs $O(n^2+np)$ per $\lambda$. Each iteration uses $O(n^2)$
operations for direct local polynomial smoothing and $O(np)$ for
index projections, data transformation, and a fixed number of
adaptive LASSO coordinate-descent sweeps. A BIC search over
$K_\lambda$ values therefore costs $O\!\left(K_\lambda T(n^2+np)\right)$,
plus initialization, which is at least quadratic in $n$ for MAVE.

\section{Subsampling Based Estimation}
As discussed after Algorithm \ref{alg1}, full-data estimation
requires $O(n^2+np)$ operations for a fixed $\lambda$ and a
fixed number of iterations. The quadratic term arises from
evaluating the local polynomial smoothers at all observations,
making the procedure computationally demanding when $n$ is
large. To reduce this computational burden, we investigate
subsampling strategies for the single-index model
\eqref{model}, aiming to balance computational efficiency
and estimation accuracy.

\subsection{General subsampling algorithm}
We take a random subsample using sampling with replacement from the full data according to the probabilities $\pi_i$, $i=1,\ldots,n$, such that $\sum_{i=1}^{n}\pi_i=1$. Here $\pi_i$ may depend on the full data $\mF_n=\{\bx_{i},Y_{i}\}_{i=1}^{n}$. Denote the subsample as $(\bx_{i}^*,Y_i^*)$, with associated subsampling probabilities $\pi_i^*$, $i=1,\ldots,r$.
Based on equations \eqref{hatgf} and \eqref{hatgdf}, the subsample estimator of $\bg$ is obtained as follows:
\begin{equation}\label{ssestimation}
\begin{split}
\bbg
=&\arg\min_{\bg}\left\{\sum_{i=1}^r\frac{(\tY^*_{i}-\tbx_{i,-1}^{*\top}\bg)^2}{n\pi_i^*}
+\lambda\sum_{j=1}^{d}v_j|\gamma_{j}|\right\}\\
=&\arg\min_{\bg}\left\{\sum_{i=1}^n\frac{R_i(\tY_{i}-\tbx_{i,-1}^\rmT\bg)^2}{n\pi_i}
+\lambda\sum_{j=1}^{d}v_j|\gamma_{j}|\right\},
\end{split}
\end{equation}
where $\tY_{i}^* = Y_{i}^*-\tilde{g}\left(\bx_{i}^{*\top}\hbg^{0}_1\right) + \tilde{g}'\left(\bx_{i}^{*\top}\hbg^{0}_1\right)\bx_{i,-1}^{*\top}\hbg^{0}$, $\tbx_{i,-1}^{*} = \tilde{g}'\left(\bx_{i}^{*\top}\hbg^{0}_1\right)\bx_{i,-1}^*$, $\tY_{i} = Y_{i}-\tilde{g}\left(\bx_{i}^\rmT\hbg^{0}_1\right) + \tilde{g}'\left(\bx_{i}^\rmT \hbg^{0}_1\right)\bx_{i,-1}^\rmT\hbg^{0}$, $\tbx_{i,-1}=\tilde{g}'\left(\bx_{i}^\rmT\hbg^{0}_1\right)\bx_{i,-1}$, and $R_i$ is the total number of times that the $i$-th observation is selected into the sample out of the $r$ sampling steps.
Here, it is necessary to weight the target function based on the subsampling probabilities $\pi_i^*$'s, because $\bm{\pi}=\{\pi_1,\ldots,\pi_n\}$ is allowed to depend on the response $Y$ and an un-weighted objective function would yield an inefficient estimator.
Moreover, $\tilde g$ and $\tilde g'$ are estimated from the same subsample
used in \eqref{ssestimation}. For a given $\boldsymbol{\gamma}_1$,
define
\[
A_{\ell,s}^{*}(u;h)
=
\sum_{k=1}^{r}
\frac{
(\mathbf{x}_k^{*\top}\boldsymbol{\gamma}_1-u)^{\ell}
(Y_k^*)^{s}
}{n\pi_k^*}
K_h\!\left(\mathbf{x}_k^{*\top}\boldsymbol{\gamma}_1-u\right),
\]
for $\ell=0,\ldots,4$ and $s=0,1$.
The estimators retain the forms in \eqref{hatgf} and \eqref{hatgdf},
with $A_{\ell,s}$ replaced by $A_{\ell,s}^{*}(u;h)$ and
$\bar A_{\ell,s}$ by $A_{\ell,s}^{*}(u;h_1)$, respectively.

After obtaining $\bbg$, we estimate the link function at a given point $\bx$ by refitting the weighted local linear estimator $\tilde g$ on the same subsample at the index $\bar{\bg}_1=(1,\bbg^{\rmT})^{\rmT}$. Algorithm \ref{generalsubsampling} summarizes the general subsampling method.

\begin{algorithm}
\caption{General subsampling algorithm}\label{generalsubsampling}
\begin{itemize}
\item Subsampling: Given the probabilities $\pi_i$, $i=1,\ldots,n$, such that $\sum_{i=1}^{n}\pi_i=1$ for the full data $\mF_n=\{\bx_{i},Y_{i}\}_{i=1}^{n}$, obtain the subsample $(\bx_{i}^*,Y_i^*)$ of size $r$ with replacement from $\mF_n$, with the corresponding subsampling probabilities $\pi_i^*$, $i=1,\ldots,r$.
 \item Estimation: Apply algorithm \ref{alg1} to obtain the subsample estimator:
 $$
\bbg
=\arg\min_{\bg}\left\{\sum_{i=1}^r\frac{(\tY^*_{i}-\tbx_{i,-1}^{*\top}\bg)^2}{n\pi_i^*}
+\lambda\sum_{j=1}^{d}v_j|\gamma_{j}|\right\}.
 $$
\end{itemize}
\end{algorithm}

Given the selected subsample, its sampling probabilities, and an
initial estimator, computing the subsample index projections requires
$O(rp)$ operations. Evaluating $\tilde g$ and $\tilde g'$ at the $r$
sampled observations using the inverse-probability-weighted
subsample requires $O(r^2)$ operations. Constructing the transformed
subsample and performing a fixed number of coordinate-descent
sweeps require $O(rp)$ operations. Therefore, for a fixed $\lambda$
and a fixed number of outer iterations, the computational complexity
of the estimation step in Algorithm \ref{generalsubsampling}
is $O(r^2+rp)$.

Compared with the full-data fitting cost of $O(n^2+np)$ in
Algorithm \ref{alg1} under the same iteration assumptions,
the estimation step reduces the smoothing cost from
$O(n^2)$ to $O(r^2)$ and the coefficient-update cost from
$O(np)$ to $O(rp)$. Algorithm~\ref{two-step} computes the data-dependent sampling
probabilities in one pass over the full data.

To study the asymptotic properties of $\bbg$, let
$\Lambda=\{j:\gamma_{0,j}\neq0\}$, and let $\Lambda^c$ be its
complement in $\{1,\ldots,d\}$. Define
$s_1=\max_{j\in\Lambda}v_j$ and $s_2=\min_{j\in\Lambda^c}v_j$.
The adaptive weights $v_j>0$ may be random but are held fixed during
the iterations. As in Algorithm \ref{alg1}, equation
\eqref{ssestimation} is applied repeatedly, with the transformed
observations and the two smoothers recomputed at the current estimate.
The estimator $\bbg$ below denotes the resulting local convergence
limit. For clarity, write $u_{\bg}(\bx)=x_1+\bx_{-1}^{\rmT}\bg$
and use $\tilde g_{\bg}(u)$ and $\tilde g'_{\bg}(u)$ to indicate
the dependence of the subsample smoothers on the index parameter.
Let $U=\bx^{\rmT}\bg_{0,1}$,
$\bm\mu(u)=E(\bx_{-1}\mid U=u)$, and
$\bar\bx_{-1}=\bx_{-1}-\bm\mu(U)$. For observation $i$, write
$U_i=\bx_i^{\rmT}\bg_{0,1}$ and
$\bar\bx_{i,-1}=\bx_{i,-1}-\bm\mu(U_i)$.
The following sufficient conditions are imposed.
\par

\noindent {\bf C1.}
$\bx$ has compact support
$\Theta$. The support of $U$ is a finite interval $[a,b]$, and its
density satisfies $0<c_f\leq f(u)\leq C_f<\infty$ on $[a,b]$.
The function $f$ has three bounded and continuous derivatives on this
interval, with one-sided derivatives at its endpoints.
\par

\noindent {\bf C2.}
The function $g_0$ has four bounded and continuous derivatives on an
open interval containing $[a,b]$. Each component of $\bm\mu$ has
three bounded and continuous derivatives on $[a,b]$.
\par

\noindent {\bf C3.}
The error satisfies $E(\varepsilon\mid\bx)=0$. There exists a
constant $C_\varepsilon<\infty$ such that
$E\{\exp(t\varepsilon)\mid\bx\}\leq
\exp(C_\varepsilon t^2/2)$ for every $t\in\mathbb R$.
\par

\noindent {\bf C4.}
The kernel $K$ is a nonnegative, symmetric, three times continuously
differentiable probability density and is strictly positive in a
neighborhood of zero. There exist constants $c_K,C_K>0$ such that
$|K^{(j)}(t)|\leq C_K\exp(-c_Kt^2)$ for $j=0,1,2,3$ and
$t\in\mathbb R$. Write $\mu_2=\int t^2K(t)\,dt>0$ and
$R(K)=\int K(t)^2\,dt$.
\par

\noindent {\bf C5.}
Let $a_r=h^2+\{\log r/(rh)\}^{1/2}$ and
$b_r=h_1^2+\{\log r/(rh_1^3)\}^{1/2}$. The bandwidths satisfy
$h,h_1\rightarrow0$, $\sqrt r\,h^2\rightarrow0$,
$rh^3/(\log r)^2\rightarrow\infty$,
$rh_1^5/(\log r)^2\rightarrow\infty$, and
$\sqrt r\,a_rb_r\rightarrow0$.
\par

\noindent {\bf C6.}
The subsampling probabilities have the form
$\pi_i=q(\bx_i,Y_i)/\sum_{\ell=1}^nq(\bx_\ell,Y_\ell)$,
where $q$ is a fixed measurable function satisfying
$0<c_q\leq q(\bx,Y)\leq C_q<\infty$ almost surely.
Conditional on the full data, the $r$ draws are independent,
with $r\rightarrow\infty$ and $r^2/n\rightarrow0$.
Let $\bSigma=E\{g_0'(U)^2
\bar\bx_{-1}\bar\bx_{-1}^{\rmT}\}$ and assume
$\bS_n=n^{-2}\sum_{i=1}^n
\pi_i^{-1}\varepsilon_i^2g_0'(U_i)^2
\bar\bx_{i,-1}\bar\bx_{i,-1}^{\rmT}
\xrightarrow{P}\bS$,
where $\bSigma$ and $\bS$ are finite and positive definite.
For each fixed interior point $u_0$,
$\tau_\pi^2(u)=\lim_{n\rightarrow\infty}
E\{\varepsilon_1^2/(n\pi_1)\mid U_1=u\}$
exists and is continuous near $u_0$, with
$\tau_\pi^2(u_0)>0$.
\\
\par
\noindent {\bf Remark 1:}
Conditions {\bf C1} and {\bf C4} ensure that the local polynomial
moment matrices are uniformly nonsingular, including the one-sided
windows near the endpoints of the index support. Conditions {\bf C2}
and {\bf C3} provide smoothness and uniform moment bounds for the
weighted smoothers and their derivatives with respect to the index
parameter. The Gaussian kernel satisfies {\bf C4}. The bandwidth
conditions in {\bf C5} control smoothing bias, derivatives of the
fitted smoothers, and products of their estimation errors. They are
compatible; for example, $h\asymp r^{-3/10}$ and
$h_1\asymp r^{-1/6}$ satisfy all these restrictions. Condition
{\bf C6} specifies a fixed sampling function and allows
response-dependent sampling, with scaled inverse weights uniformly
bounded. A similar normalized sampling-function structure is imposed
in Condition~4 of \citet{ChenDetteYu2024}.
Here the probabilities sum to one because sampling is with
replacement. The restriction $r^2/n\rightarrow0$ permits a
coupling with independent observations from a fixed sampling
distribution, as established in Lemma 1. Conditions {\bf C5} and
{\bf C6} are sufficient conditions for the asymptotic analysis and are
not needed to run the algorithms. In particular,
$\sqrt r\,h^2\rightarrow0$ requires undersmoothing relative to the
mean-squared-error optimal order $r^{-1/5}$, and $r^2/n\rightarrow0$
is a technical restriction used in the coupling argument. The
numerical studies in Section 4 use the conventional rule-of-thumb
bandwidth and moderate values of $n$, and therefore also examine the
procedure outside the regime covered by the theory. Finally, the
boundedness requirement in {\bf C6} rules out sampling probabilities
that are arbitrarily close to zero; the ideal optimal designs derived
in Section 3.2 violate it, which motivates the regularized designs
introduced there.
\\
\par
\noindent {\bf Theorem 3.1. }
Suppose conditions {\bf C1}--{\bf C6} hold and
$\|\hbg^0-\bg_0\|_2=O_P(r^{-1/2})$. Assume that
$\lambda s_1/\sqrt r\xrightarrow{P}0$ and
$\lambda s_2/\sqrt r\xrightarrow{P}\infty$.
Then, with probability approaching one, the iterations in Algorithm
\ref{generalsubsampling}, with each quadratic update solved exactly,
converge to a locally unique estimator $\bbg$ near $\bg_0$, and
$\|\bbg-\bg_0\|_2=O_P(r^{-1/2})$. Moreover, the following results
hold:
\par

\noindent (i) Consistency in selection of $\bbg$:
\[
\Pr\left(\{j:\bar\gamma_j\neq0\}=\Lambda\right)\longrightarrow1.
\]

\noindent (ii) Asymptotic normality of $\bbg$:
\[
\sqrt r(\bbg_\Lambda-\bg_{0,\Lambda})
\xrightarrow{L}N\left(\bm0,
\bSigma_{\Lambda\Lambda}^{-1}\bS_{\Lambda\Lambda}
\bSigma_{\Lambda\Lambda}^{-1}\right).
\]
Subscripts $\Lambda\Lambda$ denote the corresponding principal submatrices.
\par

\noindent (iii) Asymptotic normality of the subsample link-function
estimator: for a fixed $\bx\in\Theta$ such that
$u_0=x_1+\bx_{-1}^{\rmT}\bg_0\in(a,b)$,
\[
\sqrt{rh}\left\{
\tilde g_{\bbg}\bigl(u_{\bbg}(\bx)\bigr)-g_0(u_0)\right\}
\xrightarrow{L}N\left(0,\frac{R(K)\tau_\pi^2(u_0)}{f(u_0)}\right).
\]
Here $\xrightarrow{L}$ denotes convergence in distribution.

\subsection{Optimal subsampling probabilities}
Theorem 3.1 shows that the subsampling probabilities affect the
asymptotic variances of both the index-coefficient estimator and
the link-function estimator. Probabilities optimal for coefficient
estimation need not be optimal for the link function, whose
pointwise asymptotic variance also depends on the evaluation
point $u_0$. Since our primary interest is in index-coefficient
estimation and variable selection, we consider the A-optimal criterion
$\operatorname{tr}\{\bSigma_{\Lambda\Lambda}^{-1}
\bS_{\Lambda\Lambda}\bSigma_{\Lambda\Lambda}^{-1}\}$
and the L-optimal criterion
$\operatorname{tr}(\bS_{\Lambda\Lambda})$.
The resulting subsample is used to estimate both the index
coefficients and the link function.
\\
\par
\noindent {\bf Proposition 3.2.}
The ideal A-optimal function minimizing
$\operatorname{tr}\{\bSigma_{\Lambda\Lambda}^{-1}
\bS_{\Lambda\Lambda}\bSigma_{\Lambda\Lambda}^{-1}\}$ is
\begin{equation}\label{piA}
\pi^A=
\frac{|\varepsilon g_0'(U)|\cdot
\|\bSigma_{\Lambda\Lambda}^{-1}\bar\bx_{-1,\Lambda}\|_2}
{n\text{E}\{|\varepsilon g_0'(U)|\cdot
\|\bSigma_{\Lambda\Lambda}^{-1}\bar\bx_{-1,\Lambda}\|_2\}}.
\end{equation}
The ideal L-optimal function minimizing
$\operatorname{tr}(\bS_{\Lambda\Lambda})$ is
\begin{equation}\label{piL}
\pi^L=
\frac{|\varepsilon g_0'(U)|\cdot\|\bar\bx_{-1,\Lambda}\|_2}
{n\text{E}\{|\varepsilon g_0'(U)|\cdot\|\bar\bx_{-1,\Lambda}\|_2\}}.
\end{equation}
\\
\par
The ideal designs in Proposition 3.2 depend on unknown quantities and
can give sampling functions that approach zero or are unbounded.
For $D\in\{A,L\}$, let $a_D(Z)$ denote the numerator of the corresponding
ideal design $\pi^D$ in \eqref{piA} or \eqref{piL}. Assume $E(a_D)>0$.
With a mixing parameter $\rho\in(0,1)$ and a truncation threshold
$\tau\in(0,\infty)$, the regularized sampling function is
\begin{equation}\label{qreg}
q_{D,\rho,\tau}(Z)
=(1-\rho)\frac{\min\{a_D(Z),\tau\}}{E[\min\{a_D(Z),\tau\}]}+\rho.
\end{equation}
The resulting function has mean one. The uniform component bounds it
away from zero, and truncation gives it a finite upper bound, as
required by {\bf C6}. For a normalized sampling function $q$ with
$E(q)=1$, write
\[
\bS(q)=E\left\{\frac{\varepsilon^2g_0'(U)^2
\bar\bx_{-1}\bar\bx_{-1}^{\rmT}}{q(Z)}\right\}.
\]
By Lemma 1, this is the limit of $\bS_n$ in {\bf C6}.

The A- and L-optimal scores use the active set $\Lambda$.
A score based on all covariates can give extra weight to variation
in inactive covariates and reduce efficiency for the active coefficients.
This motivates estimating $\Lambda$ and the other quantities in
\eqref{qreg} from a uniform pilot subsample
$\{(\bx_k^0,Y_k^0),k=1,\ldots,r_0\}$ drawn with replacement.
Let $\tbg^0_1=(1,\tbg^{0\top})^\top$ be the pilot estimate obtained
from Algorithm \ref{generalsubsampling} with
$\pi_i=1/n$, and let $\hat\Lambda=\operatorname{supp}(\tbg^0)$. Let
$\hgf^0$, $\hgf^{0\prime}$ and $\hat{\bm\mu}^0$ denote the local linear
estimator of $g_0$, the local quadratic estimator of $g_0'$ and the
local linear estimator of $\bm\mu$, all computed from the pilot
subsample at the index $\tbg^0_1$. That is, $\hgf^0$ and
$\hgf^{0\prime}$ are given by \eqref{hatgf} and \eqref{hatgdf} with the
sums over the full data replaced by sums over the pilot subsample, and
\begin{equation*}
\hat{\bm\mu}^0(u)=\frac{A^0_{2,0}(u)\sum_{k=1}^{r_0}\bx^0_{k,-1}K_{h}(u^0_k-u)
-A^0_{1,0}(u)\sum_{k=1}^{r_0}\bx^0_{k,-1}(u^0_k-u)K_{h}(u^0_k-u)}
{A^0_{0,0}(u)A^0_{2,0}(u)-\{A^0_{1,0}(u)\}^2},
\end{equation*}
where $u^0_k=\bx^{0\top}_k\tbg^0_1$ and
$A^0_{\ell,0}(u)=\sum_{k=1}^{r_0}(u^0_k-u)^\ell K_h(u^0_k-u)$. Only the
components of $\hat{\bm\mu}^0$ indexed by $\hat\Lambda$ are needed.
For each full-data observation, let $\hat u_i=\bx_i^\top\tbg^0_1$,
$\hat\varepsilon_i=Y_i-\hgf^0(\hat u_i)$ and
$\hat\bx_i=\{\bx_{i,-1}-\hat{\bm\mu}^0(\hat u_i)\}_{\hat\Lambda}$, and
define the estimated scores
\begin{equation}\label{piLt}
\hat a_{L,i}=|\hat\varepsilon_i\,\hgf^{0\prime}(\hat u_i)|\cdot\|\hat\bx_i\|_2,
\end{equation}
\begin{equation}\label{piAt}
\hat a_{A,i}=|\hat\varepsilon_i\,\hgf^{0\prime}(\hat u_i)|\cdot\|\hat\bSigma^{-1}_{\hat\Lambda\hat\Lambda}\hat\bx_i\|_2,
\end{equation}
where
$\hat\bSigma_{\hat\Lambda\hat\Lambda}=r_0^{-1}\sum_{k=1}^{r_0}\hgf^{0\prime}(u^0_k)^2\hat\bx^0_k\hat\bx^{0\top}_k$
with $\hat\bx^0_k=\{\bx^0_{k,-1}-\hat{\bm\mu}^0(u^0_k)\}_{\hat\Lambda}$.
The scores $\hat a^0_{D,k}$ of the pilot observations are defined in the
same way. For $\rho\in[0,1)$ and $\tau\in(0,\infty]$, the feasible
sampling function and probabilities are
\begin{equation}\label{pihat}
\hat q_D(Z)=(1-\rho)\frac{\min\{\hat a_D(Z),\tau\}}{\hat m_D}+\rho,\qquad
\hat\pi^D_i=\frac{\hat q_D(Z_i)}{\sum_{l=1}^n\hat q_D(Z_l)},\qquad i=1,\ldots,n,
\end{equation}
where $\hat m_D=r_0^{-1}\sum_{k=1}^{r_0}\min(\hat a^0_{D,k},\tau)$. For
$\rho=0$ and $\tau=\infty$,
$\hat\pi^D_i=\hat a_{D,i}/\sum_{l=1}^n\hat a_{D,l}$ is the direct
plug-in estimator of the ideal probabilities in Proposition 3.2; this
version is used in the numerical studies in Section 4. Our theory
requires $\rho>0$ and $\tau<\infty$, which protect against very small
and very large probabilities. The resulting procedure is summarized in
Algorithm \ref{two-step}.

\begin{algorithm}
\caption{Two-step subsampling algorithm}\label{two-step}
\begin{itemize}
\item Step 1 (pilot): Draw a subsample of size $r_0$ with replacement
using the uniform probabilities $\pi_i^0=1/n$, $i=1,\ldots,n$. Compute
an initial estimator $\hbg^0_1$ (for example, MAVE) from the pilot
subsample and apply Algorithm \ref{generalsubsampling} to obtain the
pilot estimate $\tbg^0_1$ and $\hat\Lambda=\operatorname{supp}(\tbg^0)$.
From the pilot subsample, compute $\hgf^0$, $\hgf^{0\prime}$, the
components of $\hat{\bm\mu}^0$ indexed by $\hat\Lambda$,
$\hat\bSigma_{\hat\Lambda\hat\Lambda}$ and $\hat m_D$.
\item Step 2 (scoring): In one pass over the full data, compute
$\hat u_i=x_{i1}+\bx_{i,-1,\hat\Lambda}^\top\tbg^0_{\hat\Lambda}$, the
score $\hat a_{D,i}$ in \eqref{piLt} or \eqref{piAt}, and
$\hat q_D(Z_i)$ in \eqref{pihat}, $i=1,\ldots,n$; then normalize to
obtain $\hat\pi^D_i$.
\item Step 3 (estimation): Draw a subsample of size $r$ with
replacement according to $\{\hat\pi^D_i\}_{i=1}^n$, denoted by
$\{(\bx^*_i,Y^*_i,\pi^*_i),i=1,\ldots,r\}$, and compute the final
estimate $\bbg^D$ by the estimation step of Algorithm
\ref{generalsubsampling}, using the initial estimator and the adaptive
weights computed from the pilot subsample in Step 1.
\end{itemize}
\end{algorithm}

\noindent {\bf Theorem 3.3. }
Let $D\in\{A,L\}$, $\rho\in(0,1)$ and $\tau\in(0,\infty)$, and let
$\bbg^D$ be the final estimator of Algorithm \ref{two-step}. Suppose
that {\bf C1}--{\bf C4} hold, that the bandwidths of the pilot and the
final steps satisfy {\bf C5} with $r$ replaced by $r_0$ and by $r$,
respectively, that $r_0\rightarrow\infty$, $r=O(r_0)$ and
$(r_0+r)^2/n\rightarrow0$, and that $\bSigma$ and
$\bS(q_{D,\rho,\tau})$ are positive definite. Assume that the initial
estimator and the adaptive weights used in Steps 1 and 3 are computed
from the pilot subsample, with $\|\hbg^0-\bg_0\|_2=O_P(r_0^{-1/2})$, and
that the penalty conditions of Theorem 3.1 hold for the pilot step,
with $r$ replaced by $r_0$, and for the final step. Then the following
results hold.
\par
\noindent (i) Consistency in selection:
$\Pr(\hat\Lambda=\Lambda)\rightarrow1$ and
$\Pr\{\operatorname{supp}(\bbg^D)=\Lambda\}\rightarrow1$.
\par
\noindent (ii) Asymptotic normality:
\[
\sqrt r(\bbg^D_\Lambda-\bg_{0,\Lambda})
\xrightarrow{L}N\left(\bm0,
\bSigma_{\Lambda\Lambda}^{-1}\bS_{\Lambda\Lambda}(q_{D,\rho,\tau})
\bSigma_{\Lambda\Lambda}^{-1}\right).
\]
\\
\par
For fixed $D$, $\rho$ and $\tau$, the limiting distribution is the one
obtained by applying Theorem~3.1 with the known sampling function
$q_{D,\rho,\tau}$. Conditional on the pilot, the estimated function
$\hat q_D$ is fixed. With probability tending to one, regularization
bounds it between positive constants, and the corresponding covariance
term converges in probability to $\bS(q_{D,\rho,\tau})$.
The penalty conditions hold, for example, for
$v_j=|\hat\gamma^0_j|^{-1}$ and any $\lambda\rightarrow\infty$ with
$\lambda/\sqrt r\rightarrow0$, because $s_1=O_P(1)$,
$s_2^{-1}=O_P(r_0^{-1/2})$ and $r=O(r_0)$.

The asymptotic covariance in Theorem~3.3 is estimated by
\[
\bar{\bSigma}^{-1}_{\Lambda\Lambda}
\bar{\bS}_{\Lambda\Lambda}\bar{\bSigma}^{-1}_{\Lambda\Lambda}.
\]
The covariance estimate for $\bbg_\Lambda$ is $r^{-1}$ times this
matrix. Its component matrices are
\begin{align*}
\bar{\bSigma}_{\Lambda\Lambda}
&=\frac{1}{nr}\sum_{i=1}^{r}\frac{1}{\pi_i^*}
  \hat g'^{\,2}(\bx_i^{*\top}\bbg_1)
  \left[\bx_{i,-1}^*-\hat{\bm\mu}(\bx_i^{*\top}\bbg_1)\right]_\Lambda
  \left[\bx_{i,-1}^*-\hat{\bm\mu}(\bx_i^{*\top}\bbg_1)\right]_\Lambda^{\rm T},\\
\bar{\bS}_{\Lambda\Lambda}
&=\frac{1}{n^2r}\sum_{i=1}^{r}\frac{1}{(\pi_i^*)^2}
  \left[Y_i^*-\hat g(\bx_i^{*\top}\bbg_1)\right]^2
  \hat g'^{\,2}(\bx_i^{*\top}\bbg_1)\\
&\quad\times
  \left[\bx_{i,-1}^*-\hat{\bm\mu}(\bx_i^{*\top}\bbg_1)\right]_\Lambda
  \left[\bx_{i,-1}^*-\hat{\bm\mu}(\bx_i^{*\top}\bbg_1)\right]_\Lambda^{\rm T}.
\end{align*}

\section{Numerical Studies}
\subsection{Simulation studies}
We first conduct Monte Carlo simulation studies to assess the finite-sample performance of the proposed procedures and then demonstrate the application of the proposed method with a real dataset. All code is written in R environment on a desktop with 16 GB RAM with processor 2.9 GHz Intel Core i7-10700.

To estimate the unknown function $g(\cdot)$, we use the Gauss kernel function $K(u) = 1/\sqrt{2\pi}\exp(-u^2/2)$. The performance of Algorithm \ref{alg1} depends on the selection of the bandwidths $h,h_1 $ and tuning parameters $\lambda$ for ALASSO. More importantly, the optimal subsampling method proposed for the single-index regression model also relies on the choice of bandwidth and tuning parameters, since the optimal sampling probabilities depend on the estimation of the derivative of the link function.
 According to \citet{Carroll1997}, we choose the bandwidths: $h=h_1 = sr^{-1/5}$, where $s$ is the median of the standard deviations of the predictor variables. The initial value $\hat{{\bf\bg}}^{0}_1$ throughout this paper is obtained by the MAVE method \citep{Xia2006}, which is implemented by the R package ``MAVE''. To select the tuning parameters $\lambda$, we use the following BIC criterion
 $$
 \text{BIC}(\lambda)=\log\left\{\frac{1}{r}\sum_{i=1}^r \frac{\left[y_i^* - g(\bx_{i}^{*\top} \bbg_1)\right]^2}{n\pi^*_i}\right\} + \frac{\log(r)}{r} d_0,
 $$
 where $d_0$ denotes the number of nonzero coefficients in the model.
 We measure the performance of the estimation using the mean squared error (MSE):
$$\text{MSE}=\frac{1}{S}\sum_{s=1}^{S}\|\bbg^{(s)}-\bg_{0}\|^2,$$
where $\bbg^{(s)}$ is the estimate from the $s$-th repetition.  We fix the full data size $n = 5000$. All the simulations are based on $S=200$ replications. To show the effect of the subsample size $r$, we implement Algorithm \ref{two-step} with $r$ taking values $500, 700, 900, 1100$ and fixing $r_0=500$. Uniform subsampling is performed with subsample size $r$ for fair comparisons.

We report the results of subsampling approaches based on $\hat{\pi}^L$ (L-Opt), $\hat{\pi}^A$ (A-Opt) and uniform (UNIF).
As benchmarks, we also show the results of full-data analysis with LASSO (LASSO) and adaptive LASSO (ALASSO), respectively. For better presentation, we
show MSEs on the $\log_{10}$ scale.

To assess the computational efficiency of the subsampling strategies, we record the computing times of the three subsampling strategies (UNIF, A-Opt, L-Opt) using \textbf{proc.time()}. The computing times for full-data LASSO and ALASSO are also given for comparison.

{\bf Example 1}. We generate the data from the following model
$$
Y = \sin\left(\mathbf{x}^\top \boldsymbol{\gamma}_{01}\right) + \varepsilon,
$$
where  $\varepsilon \sim N(0,\sigma^2)$. The covariates $ \mathbf{x}=(X_1,\ldots,X_{p})^\top $ are independent and identically distributed from $N(0,0.6)$, and we set $\gamma_{01}=0.5$, $\gamma_{04}=2/3$, with all other elements of ${\bf\bm{\gamma}}_{0}$ being 0. We take the number of covariates $p = 10, 20$, and $\sigma = 0.2, 0.5$.

\begin{figure}[H]
\centering
\begin{minipage}[b]{0.495\textwidth}
  \centering
  \includegraphics[width=\linewidth]{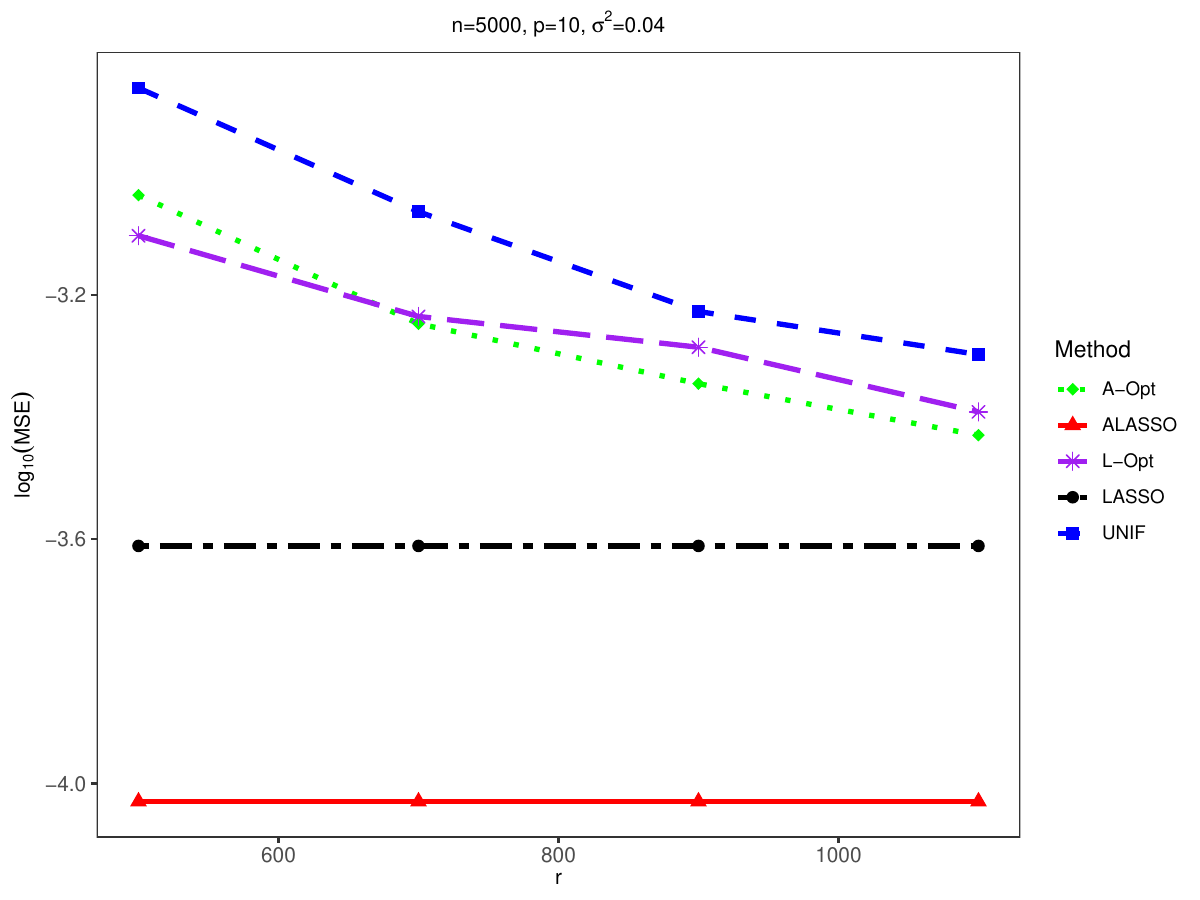}
\end{minipage}\hfill
\begin{minipage}[b]{0.495\textwidth}
  \centering
  \includegraphics[width=\linewidth]{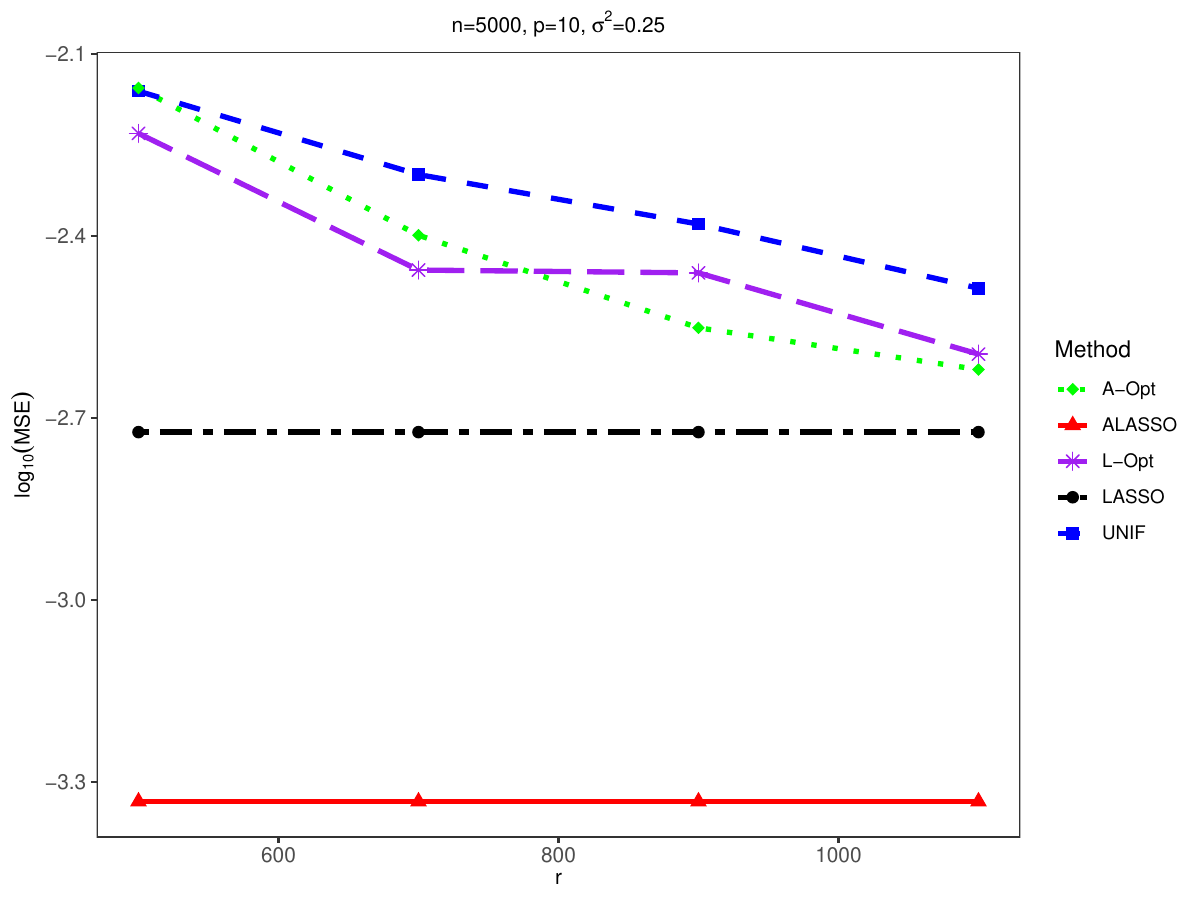}
\end{minipage}
\par\medskip
\begin{minipage}[b]{0.495\textwidth}
  \centering
  \includegraphics[width=\linewidth]{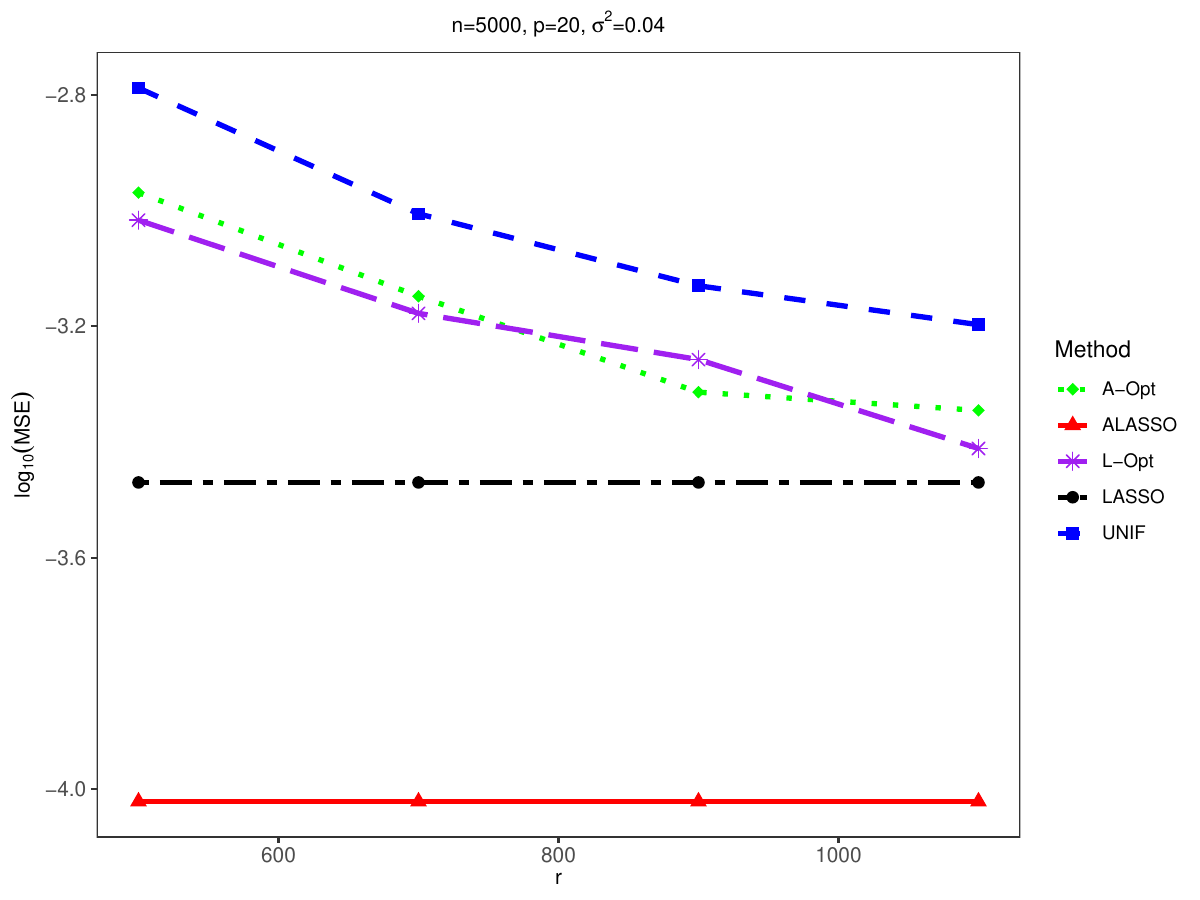}
\end{minipage}\hfill
\begin{minipage}[b]{0.495\textwidth}
  \centering
  \includegraphics[width=\linewidth]{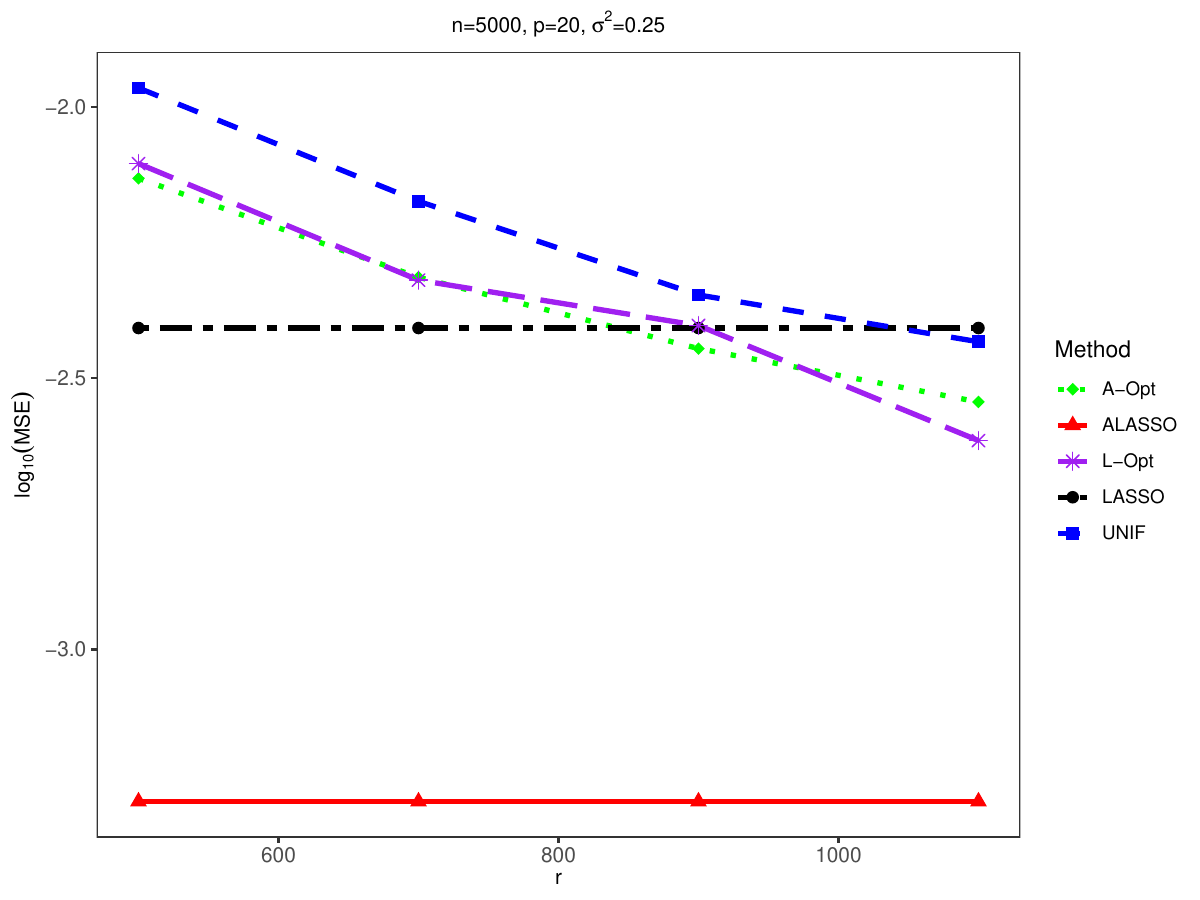}
\end{minipage}
\caption{The MSEs for Example 1.}\label{ex1}
\end{figure}
From Figure \ref{ex1}, we can see that across all combinations of dimensionality and noise level, the proposed A-Opt and L-Opt methods yield substantially smaller MSE than UNIF, with L-Opt performing similarly to A-Opt in most scenarios. As the noise variance rises from $0.04$ to $0.25$, the MSEs of LASSO and ALASSO deteriorate markedly. As the subsample size $r$ increases, the results of A-Opt and L-Opt gradually approach those of the full sample. Moreover, when the subsample size
$r$ exceeds 1000 with $p=20, \sigma^2=0.25$, A-Opt and L-Opt perform similar with LASSO. These findings indicate that the proposed optimal subsampling procedures effectively improve estimation precision in large-sample sparse single-index models and are superior to uniform subsampling.

\begin{table}[h]
\centering
\caption{Average computation time (in seconds) for Example 1.}\label{t1}
\begin{tabular}{lrrrrrr}
\toprule
Method&$r$ & \multicolumn{2}{c}{$p=10$} & & \multicolumn{2}{c}{$p=20$} \\
\cmidrule{3-4} \cmidrule{6-7}
& & $\sigma^2=0.04$ & $\sigma^2=0.25$ & & $\sigma^2=0.04$ & $\sigma^2=0.25$ \\
\midrule

\multirow{4}{*}{UNIF}
& 500  & 5.14      & 7.75       & & 6.25      & 10.43 \\
& 700  & 9.45      & 13.97      & & 11.44     & 17.98 \\
& 900  & 14.83     & 21.56      & & 17.23     & 26.87 \\
& 1100 & 23.99     & 33.43      & & 26.15     & 40.36 \\
\midrule

\multirow{4}{*}{A-Opt}
& 500  & 13.08     & 18.01      & & 14.50     & 24.04 \\
& 700  & 18.08     & 25.33      & & 20.65     & 30.70 \\
& 900  & 25.93     & 34.72      & & 28.32     & 43.08 \\
& 1100 & 35.57     & 45.61      & & 40.60     & 58.69 \\
\midrule

\multirow{4}{*}{L-Opt}
& 500  & 13.35     & 18.26      & & 14.61     & 23.57 \\
& 700  & 18.30     & 24.43      & & 20.83     & 31.55 \\
& 900  & 25.38     & 33.29      & & 30.19     & 43.13 \\
& 1100 & 35.56     & 46.98      & & 39.49     & 58.41 \\
\midrule

\multirow{1}{*}{LASSO}
&       & 554.71    & 659.40     & & 554.85    & 622.79 \\
\multirow{1}{*}{ALASSO}
&       & 439.01    & 548.88     & & 523.87    & 618.50 \\

\bottomrule
\end{tabular}
\end{table}

Table \ref{t1} summarizes the average computation times (in seconds) across different subsample sizes $r$, predictor dimensions $p$, and noise levels $\sigma^2$. UNIF exhibits the lowest computational costs in every setting. A-Opt and L-Opt incur nearly identical computational burdens across all scenarios, and their run times increase with both $r$ and $p$. Most importantly, although our subsampling methods are more computationally intensive than uniform subsampling, A-opt and L-opt are still orders of magnitude faster than the full-sample penalized method (LASSO and ALASSO). These results demonstrate that the proposed optimal subsampling schemes maintain favorable computational efficiency while achieving superior estimation accuracy, effectively striking a balance between statistical performance and practical feasibility compared to computationally prohibitive full-data analyses.

\begin{table}[h]
\centering
\caption{Variable selection for Example 1 with $\sigma^2=0.04$.}\label{s14}
\begin{tabular}{llccccc}
\toprule
Method&$r$ &  \multicolumn{2}{c}{$p=10$} & & \multicolumn{2}{c}{$p=20$}  \\
 \cmidrule{3-4} \cmidrule{6-7}
& & FP & FN & &  FP & FN    \\ \midrule
\multirow{4}{*}{UNIF}
& 500   & 0.14  (0.38) & 0 (0) && 0.32  (0.57) & 0 (0)\\
& 700   & 0.09  (0.31) & 0 (0) && 0.14  (0.39) & 0 (0)\\
& 900   & 0.03  (0.17) & 0 (0) && 0.09  (0.31) & 0 (0)\\
& 1100  & 0.11  (0.39) & 0 (0) && 0.18  (0.49) & 0 (0)\\\midrule
\multirow{4}{*}{A-Opt}
& 500   & 0.03  (0.17) & 0 (0) && 0.06  (0.27) & 0 (0)\\
& 700   & 0.03  (0.17) & 0 (0) && 0.06  (0.25) & 0 (0)\\
& 900   & 0.07  (0.32) & 0 (0) && 0.14  (0.57) & 0 (0)\\
& 1100  & 0.01  (0.07) & 0 (0) && 0.05  (0.31) & 0 (0)\\\midrule
\multirow{4}{*}{L-Opt}
& 500   & 0.03  (0.17) & 0 (0) && 0.05  (0.25) & 0 (0)\\
& 700   & 0.06  (0.24) & 0 (0) && 0.13  (0.49) & 0 (0)\\
& 900   & 0.03  (0.17) & 0 (0) && 0.08  (0.34) & 0 (0)\\
& 1100  & 0.04  (0.18) & 0 (0) && 0.07  (0.33) & 0 (0)\\\midrule
\multirow{1}{*}{LASSO}
&       & 0.73  (0.87) & 0 (0) && 1.41  (1.07) & 0 (0) \\
\multirow{1}{*}{ALASSO}
&       & 0.03  (0.17) & 0 (0) && 0.02  (0.12) & 0 (0) \\
\bottomrule
\end{tabular}
\end{table}

\begin{table}[h]
\centering
\caption{Variable selection for Example 1 with $\sigma^2=0.25$.}\label{s15}
\begin{tabular}{llccccc}
\toprule
Method&$r$ & \multicolumn{2}{c}{$p=10$} & & \multicolumn{2}{c}{$p=20$}  \\
 \cmidrule{3-4} \cmidrule{6-7}
& & FP & FN & &  FP & FN    \\ \midrule
\multirow{4}{*}{UNIF}
& 500   & 0.11  (0.35) & 0 (0) && 0.47  (0.85) & 0 (0)\\
& 700   & 0.11  (0.34) & 0 (0) && 0.24  (0.68) & 0 (0)\\
& 900   & 0.10  (0.34) & 0 (0) && 0.23  (0.56) & 0 (0)\\
& 1100  & 0.16  (0.44) & 0 (0) && 0.32  (0.60) & 0 (0)\\\midrule
\multirow{4}{*}{A-Opt}
& 500   & 0.09  (0.32) & 0 (0) && 0.17  (0.41) & 0 (0)\\
& 700   & 0.09  (0.36) & 0 (0) && 0.18  (0.46) & 0 (0)\\
& 900   & 0.11  (0.32) & 0 (0) && 0.18  (0.50) & 0 (0)\\
& 1100  & 0.06  (0.30) & 0 (0) && 0.14  (0.40) & 0 (0)\\\midrule
\multirow{4}{*}{L-Opt}
& 500   & 0.08  (0.32) & 0 (0) && 0.14  (0.44) & 0 (0)\\
& 700   & 0.12  (0.35) & 0 (0) && 0.12  (0.34) & 0 (0)\\
& 900   & 0.05  (0.24) & 0 (0) && 0.07  (0.30) & 0 (0)\\
& 1100  & 0.09  (0.38) & 0 (0) && 0.07  (0.27) & 0 (0)\\\midrule
\multirow{1}{*}{LASSO}
&       & 1.03  (0.97) & 0 (0) && 1.05  (1.17) & 0 (0) \\
\multirow{1}{*}{ALASSO}
&       & 0.03  (0.17) & 0 (0) && 0.05  (0.22) & 0 (0) \\
\bottomrule
\end{tabular}
\end{table}

Tables \ref{s14} and \ref{s15} present the variable selection performance of five methods (UNIF, A-Opt, L-Opt, LASSO, and ALASSO) for Example 1, using two metrics: false positives (FP, the number of noise covariates incorrectly included in the model) and false negatives (FN, the number of signal covariates incorrectly excluded from the model), with standard deviations in parentheses. Across all settings, the FN values and their standard deviations are uniformly zero, indicating that all methods successfully retain all true signal covariates without omission. LASSO produces the highest FP and largest variability, while ALASSO achieves the lowest FP overall. All subsampling schemes control false positives well and maintain perfect recall. Compared with UNIF, the optimal designs generally reduce the number of false positives, most clearly for $p=20$: at $r=500$, the average FP decreases from 0.32 under UNIF to 0.06 and 0.05 under A-Opt and L-Opt when $\sigma^2=0.04$, and from 0.47 to 0.17 and 0.14 when $\sigma^2=0.25$, although full-data ALASSO remains the best. Because the signals in these designs are strong enough for every method to retain all relevant covariates, the main benefit of the optimal designs lies in estimation efficiency, as demonstrated by the MSE comparisons in Figure \ref{ex1}, where both A-Opt and L-Opt yield substantially smaller MSEs than UNIF across all settings; the reduction in false positives indicates that the informative subsample also benefits the selection step.

{\bf Example 2}.  This example considers the following model
$$
Y = \bx^\top \boldsymbol{\gamma}_{01} + 0.3(\bx^\top \boldsymbol{\gamma}_{01})^2 + \varepsilon,
$$
where the covariates $ \bx=(X_1,\ldots,X_{p})^\top $ are independent and identically distributed from $N(0,1)$, $\boldsymbol{\gamma}_{01} = (1,0.5, 0.5,  0, \ldots,0)^\top$. The random error $\varepsilon$ is the same as in Example 1.

\begin{figure}[!htbp]
\centering
\begin{minipage}[b]{0.495\textwidth}
  \centering
  \includegraphics[width=\linewidth]{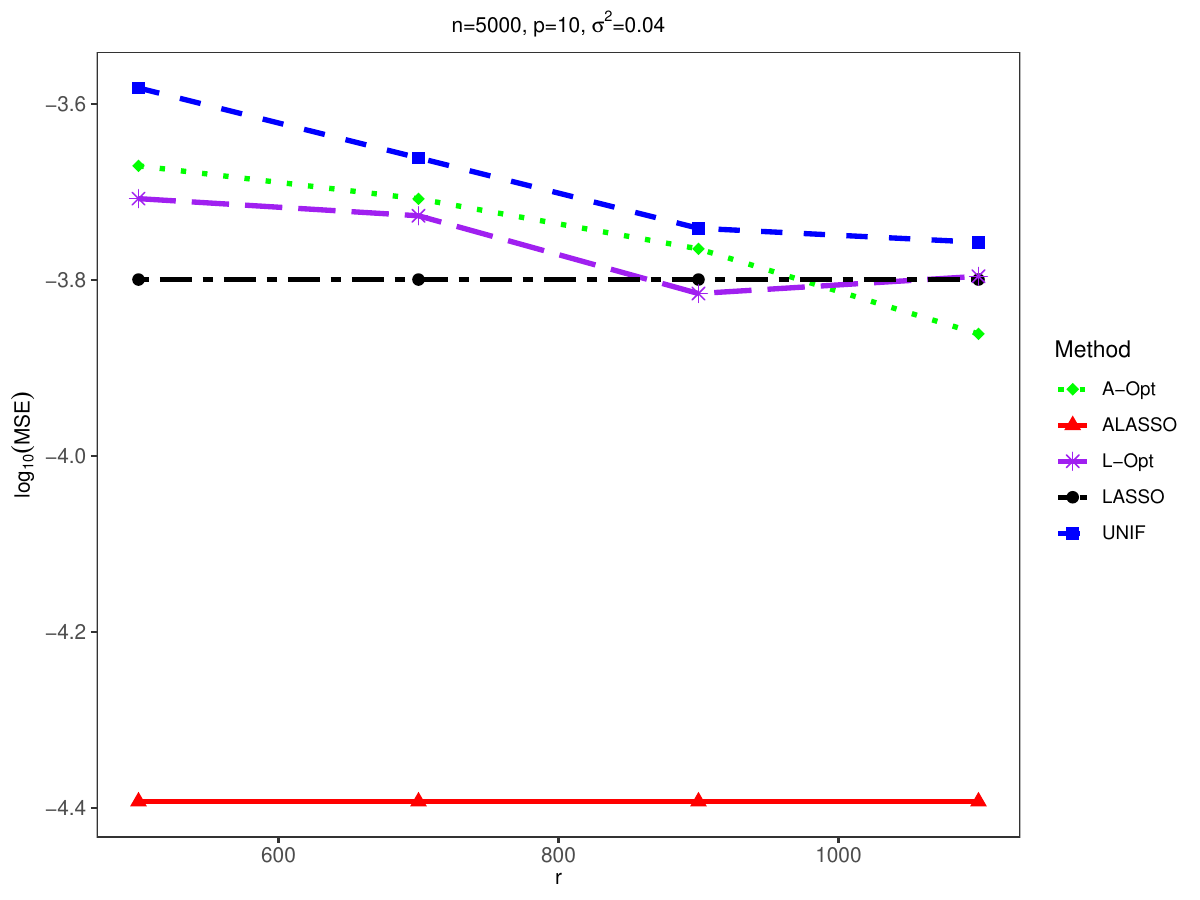}
\end{minipage}\hfill
\begin{minipage}[b]{0.495\textwidth}
  \centering
  \includegraphics[width=\linewidth]{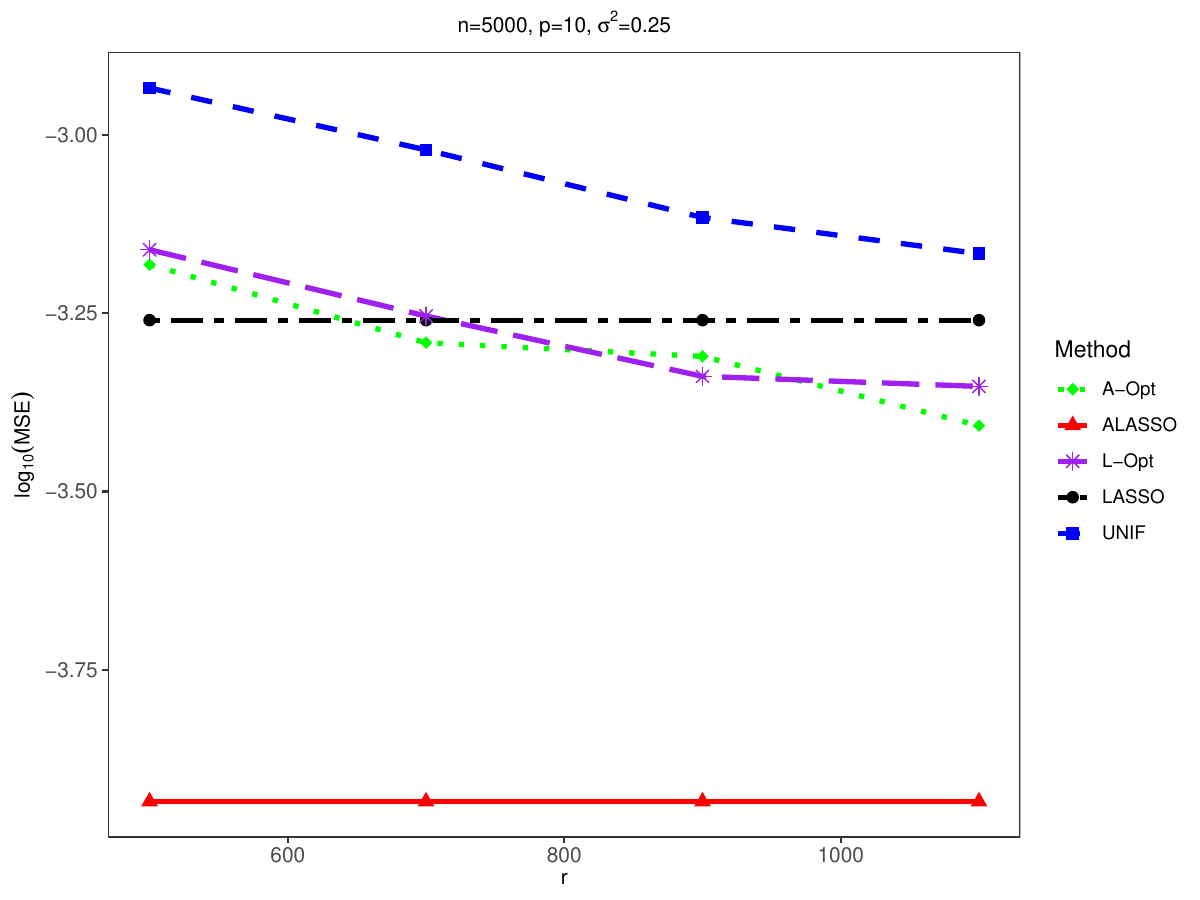}
\end{minipage}
\par\medskip
\begin{minipage}[b]{0.495\textwidth}
  \centering
  \includegraphics[width=\linewidth]{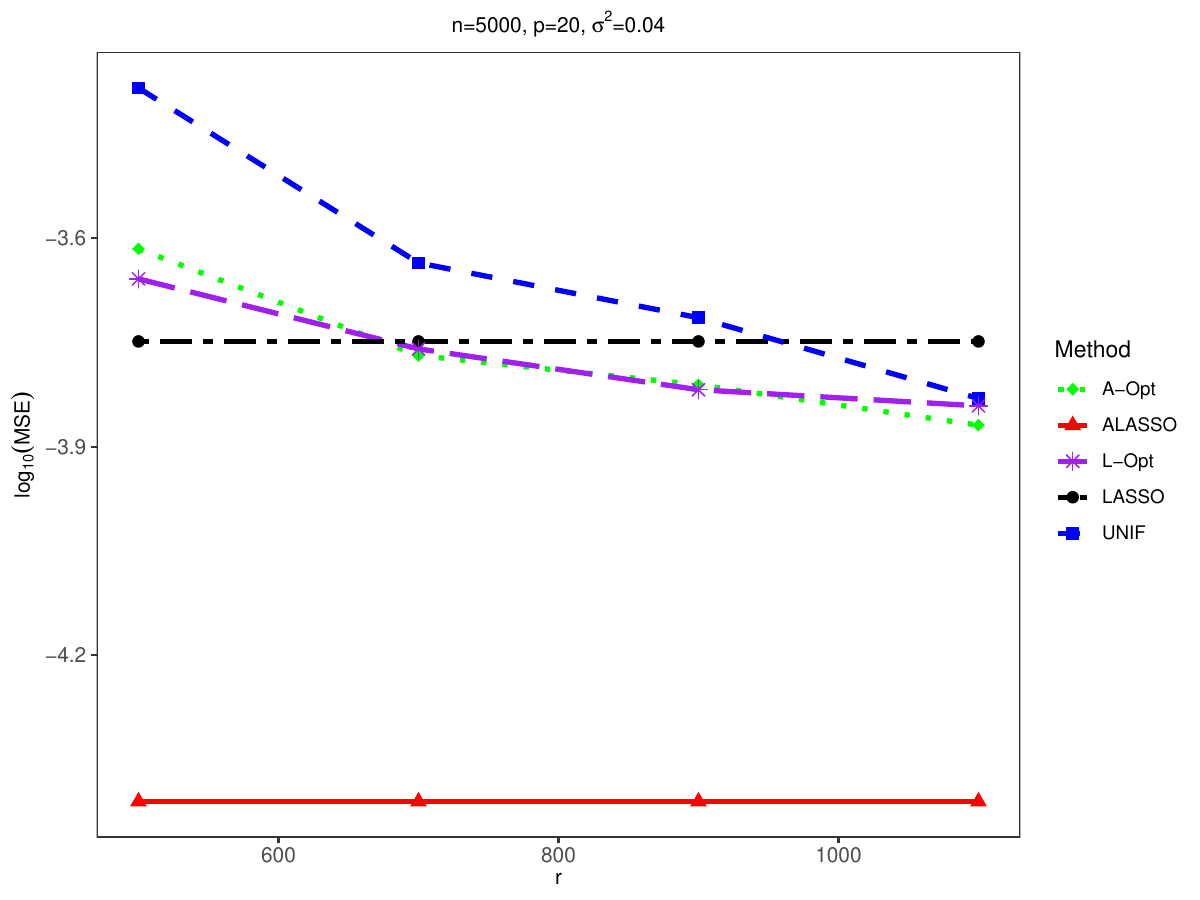}
\end{minipage}\hfill
\begin{minipage}[b]{0.495\textwidth}
  \centering
  \includegraphics[width=\linewidth]{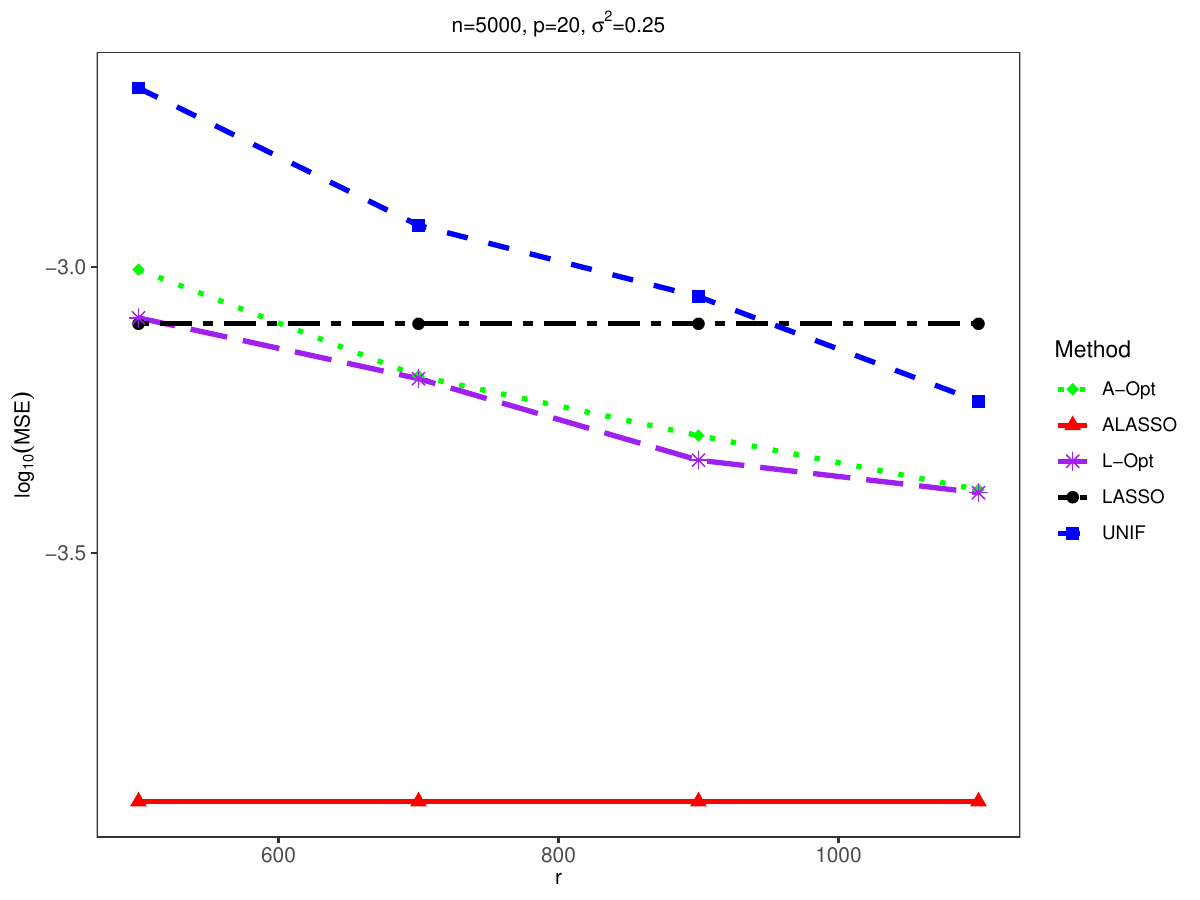}
\end{minipage}
\caption{The MSEs for Example 2.}\label{ex2}
\end{figure}

Figure \ref{ex2} shows that the results are similar to those in Figure \ref{ex1}. The average computation times in Table \ref{t2} follow the same clear trends observed in Table \ref{t1}. Computation time increases with larger subsample size $r$, higher dimension $p$, and greater noise variance $\sigma^2$. Among the sampling approaches, UNIF is consistently the fastest, while A-Opt and L-Opt incur only a moderate, manageable overhead.
Tables \ref{s24} and \ref{s25} show the same consistent pattern as in Example 1: FN is uniformly zero for all methods, so every method correctly selects all four true signals. The optimal designs again tend to produce fewer false positives than UNIF, especially for $p=20$ at $r=500$ and $r=1100$, whereas there is no systematic difference between A-Opt and L-Opt. Full-sample LASSO has much higher FP, while ALASSO performs better but still not uniformly better than the subsampling approaches in high-noise cases.

\begin{table}[h]
\centering
\caption{Average computation time (in seconds) for Example 2.}\label{t2} \begin{tabular}{llrrrrr}
\toprule
Method&$r$ & \multicolumn{2}{c}{$p=10$} & & \multicolumn{2}{c}{$p=20$} \\ \cmidrule{3-4} \cmidrule{6-7} & & $\sigma^2=0.04$ & $\sigma^2=0.25$ & & $\sigma^2=0.04$ & $\sigma^2=0.25$ \\ \midrule
\multirow{4}{*}{UNIF}
& 500  & 6.19      & 7.55       & & 6.70      & 7.98  \\
& 700  & 12.02     & 13.90      & & 12.35     & 15.21 \\
& 900  & 18.94     & 23.01      & & 20.39     & 24.31 \\
& 1100 & 30.46     & 35.98      & & 30.32     & 35.13 \\
\midrule

\multirow{4}{*}{A-Opt}
& 500  & 16.85     & 18.96      & & 18.20     & 20.22 \\
& 700  & 22.06     & 26.16      & & 25.24     & 28.51 \\
& 900  & 30.54     & 35.59      & & 34.11     & 39.50 \\
& 1100 & 42.22     & 49.75      & & 47.67     & 55.06 \\
\midrule

\multirow{4}{*}{L-Opt}
& 500  & 16.53     & 18.65      & & 18.18     & 20.15 \\
& 700  & 22.59     & 26.33      & & 24.98     & 28.59 \\
& 900  & 29.75     & 35.76      & & 34.94     & 39.88 \\
& 1100 & 41.71     & 50.29      & & 47.74     & 54.33 \\
\midrule

\multirow{1}{*}{LASSO}
&       & 911.73    & 896.31     & & 908.84    & 918.48 \\
\multirow{1}{*}{ALASSO}
&       & 610.11    & 693.56     & & 611.64    & 721.69 \\
\bottomrule
\end{tabular}
\end{table}

\begin{table}[h]
\centering
\caption{Variable selection for Example 2 with $\sigma^2=0.04$.}\label{s24}
\begin{tabular}{llccccccc}
\toprule
Method&$r$ & \multicolumn{2}{c}{$p=10$} & & \multicolumn{2}{c}{$p=20$} \\
 \cmidrule{3-4} \cmidrule{6-7}
& & FP & FN  & & FP & FN  \\ \midrule
\multirow{4}{*}{UNIF}
& 500   & 0.11  (0.31) & 0 (0) && 0.28  (0.55) & 0 (0)\\
& 700   & 0.03  (0.17) & 0 (0) && 0.08  (0.27) & 0 (0)\\
& 900   & 0.01  (0.07) & 0 (0) && 0.04  (0.18) & 0 (0)\\
& 1100  & 0.06  (0.24) & 0 (0) && 0.14  (0.39) & 0 (0)\\\midrule
\multirow{4}{*}{A-Opt}
& 500   & 0.00  (0.00) & 0 (0) && 0.03  (0.16) & 0 (0)\\
& 700   & 0.03  (0.17) & 0 (0) && 0.03  (0.17) & 0 (0)\\
& 900   & 0.05  (0.22) & 0 (0) && 0.07  (0.29) & 0 (0)\\
& 1100  & 0.04  (0.18) & 0 (0) && 0.03  (0.16) & 0 (0)\\\midrule
\multirow{4}{*}{L-Opt}
& 500   & 0.02  (0.14) & 0 (0) && 0.03  (0.17) & 0 (0)\\
& 700   & 0.08  (0.35) & 0 (0) && 0.10  (0.41) & 0 (0)\\
& 900   & 0.03  (0.16) & 0 (0) && 0.05  (0.24) & 0 (0)\\
& 1100  & 0.03  (0.19) & 0 (0) && 0.03  (0.20) & 0 (0)\\\midrule
\multirow{1}{*}{LASSO}
&       & 1.03  (1.16) & 0 (0) && 1.60  (1.23) & 0 (0) \\
\multirow{1}{*}{ALASSO}
&       & 0.02  (0.14) & 0 (0) && 0.02  (0.12) & 0 (0) \\
\bottomrule
\end{tabular}
\end{table}

\begin{table}[h]
\centering
\caption{Variable selection for Example 2 with $\sigma^2=0.25$.}\label{s25}
\begin{tabular}{llccccccc}
\toprule
Method&$r$ & \multicolumn{2}{c}{$p=10$} & & \multicolumn{2}{c}{$p=20$} \\
 \cmidrule{3-4} \cmidrule{6-7}
& & FP & FN  & & FP & FN  \\ \midrule
\multirow{4}{*}{UNIF}
& 500   & 0.11  (0.31) & 0 (0) && 0.35  (0.77) & 0 (0)\\
& 700   & 0.04  (0.18) & 0 (0) && 0.13  (0.39) & 0 (0)\\
& 900   & 0.03  (0.17) & 0 (0) && 0.10  (0.34) & 0 (0)\\
& 1100  & 0.10  (0.33) & 0 (0) && 0.24  (0.50) & 0 (0)\\\midrule
\multirow{4}{*}{A-Opt}
& 500   & 0.02  (0.14) & 0 (0) && 0.08  (0.28) & 0 (0)\\
& 700   & 0.04  (0.18) & 0 (0) && 0.09  (0.28) & 0 (0)\\
& 900   & 0.07  (0.25) & 0 (0) && 0.15  (0.39) & 0 (0)\\
& 1100  & 0.04  (0.18) & 0 (0) && 0.06  (0.23) & 0 (0)\\\midrule
\multirow{4}{*}{L-Opt}
& 500   & 0.04  (0.21) & 0 (0) && 0.06  (0.25) & 0 (0)\\
& 700   & 0.06  (0.24) & 0 (0) && 0.09  (0.28) & 0 (0)\\
& 900   & 0.04  (0.18) & 0 (0) && 0.04  (0.26) & 0 (0)\\
& 1100  & 0.03  (0.19) & 0 (0) && 0.01  (0.10) & 0 (0)\\\midrule
\multirow{1}{*}{LASSO}
&       & 1.26  (1.15) & 0 (0) && 1.69  (1.14) & 0 (0) \\
\multirow{1}{*}{ALASSO}
&       & 0.03  (0.16) & 0 (0) && 0.03  (0.16) & 0 (0) \\
\bottomrule
\end{tabular}
\end{table}

\subsection{Beijing multi-site air-quality data}
The Beijing multi-site air-quality dataset, obtained from the UCI Machine Learning Repository \url{https://archive.ics.uci.edu/dataset/501/beijing+multi+site+air+quality+data}, comprises 388,817 hourly observations after removing cases with missing values. The data were collected from 12 state-controlled monitoring stations across Beijing over the period from March 1, 2013 to February 28, 2017. For each air-quality site, the corresponding meteorological variables were matched with the nearest weather station operated by the China Meteorological Administration. The recorded variables include the concentration of fine particulate matter with aerodynamic diameter $\le 2.5~\mu$m (PM$_{2.5}$, in $\mu$g/m$^3$) and seven covariates: sulfur dioxide (SO$_2$), nitrogen dioxide (NO$_2$), carbon monoxide (CO), temperature (TEMP), atmospheric pressure (PRES), dew point temperature (DEWP), and wind speed (WSPM).

In this study, the single-index model \eqref{model} is used to fit the data. We only consider the data of the first site. The first 20000 data points are used for the estimation and the remaining 12642 data are
used for the prediction.  Furthermore, we evaluate the performance of different subsampling methods based on the mean absolute prediction error (MAPE) of the predictions,
\begin{equation*}
\text{MAPE} = \frac{1}{n} \sum_{i=1}^{n} \lvert \text{PM}_{2.5i} - \widehat{\text{PM}}_{2.5i} \rvert,
\end{equation*}
and mean squared prediction error (MSPE) of the predictions,
\begin{equation*}
\text{MSPE} = \frac{1}{n} \sum_{i=1}^{n} (\text{PM}_{2.5i} - \widehat{\text{PM}}_{2.5i} )^2,
\end{equation*}
where $\widehat{\text{PM}}_{2.5i}$ is the fitted value of $\text{PM}_{2.5i}$, $i = 1, \ldots, n$ with $n = 12{,}642$. $\widehat{\text{PM}}_{2.5i}=\tilde g_{\bbg}\{u_{\bbg}(\bx_i)\}$ is computed from the model fitted on the subsample.

We compare three subsampling strategies: UNIF, A-Opt, and L-Opt. All
empirical results for MAPE, MSPE, and computation time are averaged
over 100 independent replications and are summarized in
Table \ref{air}. For the two-step sampling framework, we fix the size
of the pilot uniform subsample as $r_0=500$ and set the target
subsample size $r$ to $500, 700, 900, 1100$.

In terms of MSPE, both A-Opt and L-Opt outperform UNIF at all four
subsample sizes. Specifically, relative to UNIF, A-Opt reduces MSPE by
$9.64\%$, $9.99\%$, $5.19\%$, and $9.01\%$ at
$r=500,700,900,1100$, respectively, while L-Opt reduces it by
$9.70\%$, $8.66\%$, $10.71\%$, and $7.63\%$.  Thus both optimal designs deliver clear and
consistent MSPE gains over uniform subsampling. A-Opt has a narrower MSPE range
($3053.41$--$3246.20$) and is therefore more stable across different
subsample sizes. In contrast, the MAPE values are similar across the
three methods. Hence, the advantage of the proposed optimal
subsampling methods in this application lies mainly in reducing
squared prediction error rather than absolute prediction error.

From the perspective of computational efficiency, UNIF is the fastest
because it avoids calculating data-driven optimal sampling
probabilities. A-Opt and L-Opt require about $1$--$2$ times the
UNIF runtime, and this relative overhead decreases as $r$ increases.
This moderate extra computational cost is acceptable given the
consistent MSPE reduction, so the two optimal subsampling methods
provide a favorable trade-off between prediction accuracy and
computational burden for the air-quality data.

\begin{table}[H]
\centering
\caption{Results for Beijing multi-site air-quality data set.}\label{air}
\begin{tabular}{ccccc}
\toprule
Method&$r$ &  MSPE &  MAPE &  Computation time   \\ \midrule
\multirow{4}{*}{UNIF}
& 500   & 3510.89 &31.07 & 36.52 \\
& 700   & 3392.19 &30.61 & 69.48 \\
& 900   & 3351.86 &30.13 &117.60 \\
& 1100  & 3567.58 &30.30 &197.87 \\\midrule
\multirow{4}{*}{A-Opt}
& 500   & 3172.55 &31.15 & 76.61 \\
& 700   & 3053.41 &30.90 &111.03 \\
& 900   & 3177.87 &30.84 &159.86 \\
& 1100  & 3246.20 &30.82 &242.24 \\\midrule
\multirow{4}{*}{L-Opt}
& 500   & 3170.44 &31.56 & 76.55 \\
& 700   & 3098.60 &31.03 &110.60 \\
& 900   & 2992.76 &30.65 &159.31 \\
& 1100  & 3295.36 &30.91 &241.53 \\
\bottomrule
\end{tabular}
\end{table}

\section{Discussion}\label{sec5}
This paper addresses the computational cost of estimation and variable
selection in sparse single-index models with large samples and an unknown
link function. The proposed two-step method uses a uniform pilot subsample
to estimate the active set and constructs A- and L-optimal sampling scores
targeting the active coefficients. The final fit uses inverse-probability-weighted local polynomial smoothing and adaptive LASSO on the second
subsample. Under fixed-dimensional asymptotics, the method consistently
selects the active set, and the active coefficient estimates have the same
limiting distribution as under the known regularized sampling rule. A next
step is to study ultrahigh-dimensional settings, where the number of
covariates can far exceed the pilot subsample size, and to determine when
pilot-stage screening or penalization can support reliable variable
selection and inference.

\appendix
\section{Proofs}
Throughout the proofs, let $P$ denote the distribution of
$Z=(\bx,Y)$ and normalize the sampling function in {\bf C6} so that
$E_P(q)=1$, without changing the sampling probabilities.
\par

\medskip\noindent {\bf Lemma 1.}
Under condition {\bf C6}, the ordered subsample can be coupled with
$r$ independent observations from $dQ=q\,dP$ with discrepancy
probability $O(r^2/n)$. Moreover,
$c_n=n^{-1}\sum_{i=1}^nq(Z_i)\xrightarrow{P}1$ and
$1/(n\pi_i)=c_n/q(Z_i)$.
\\
\par
\noindent {\bf Proof.}
Propose indices uniformly from $\{1,\ldots,n\}$ and accept index
$i$ with probability $q(Z_i)/C_q$. Conditional on $\mF_n$, the
accepted indices are independent with probabilities $\pi_i$.
Replacing each proposal by a fresh observation from $P$ produces
independent accepted observations from $Q$, with acceptance
probability $1/C_q$. Couple these samplers by assigning each fresh
observation to the proposed index on its first appearance and using
the same acceptance uniform variable. They agree until an index repeats.
The number $L_r$ of proposals for $r$ acceptances in the fresh sampler
is negative binomial, with $E(L_r^2)=O(r^2)$, and is independent of
the proposed indices. The collision probability is therefore at most
$E\{L_r(L_r-1)\}/(2n)=O(r^2/n)=o(1)$.
The remaining assertions follow from the law of large numbers and
the definition of $\pi_i$.
\par

The identity for $1/(n\pi_i)$ also gives
\[
\bS_n=\frac{c_n}{n}\sum_{i=1}^n
\frac{\varepsilon_i^2g_0'(U_i)^2
\bar\bx_{i,-1}\bar\bx_{i,-1}^{\rmT}}{q(Z_i)}
\xrightarrow{P}
\bS=E_P\left\{\frac{\varepsilon^2g_0'(U)^2
\bar\bx_{-1}\bar\bx_{-1}^{\rmT}}{q(Z)}\right\}.
\]
Conditioning on $U_1=u$ and averaging over the other observations yields
\[
E\left\{\frac{\varepsilon_1^2}{n\pi_1}\,\middle|\,U_1=u\right\}
=\frac1n E(\varepsilon^2\mid U=u)
+\left(1-\frac1n\right)E_P\left\{\frac{\varepsilon^2}{q(Z)}\,\middle|\,U=u\right\},
\]
so $\tau_\pi^2(u)=E_P\{\varepsilon^2/q(Z)\mid U=u\}$.
\\
\par
\medskip\noindent {\bf Lemma 2.}
Suppose {\bf C1}--{\bf C6} hold. Write
$G_r(\bg,\bx)=\tilde g_{\bg}\{u_{\bg}(\bx)\}$ and
$D_r(\bg,\bx)=\tilde g'_{\bg}\{u_{\bg}(\bx)\}$ for the refitted
link and slope on the same weighted subsample. Then
$\sup_{u\in[a,b]}|\tilde g_{\bg_0}(u)-g_0(u)|=O_P(a_r)$ and
$\sup_{u\in[a,b]}|\tilde g'_{\bg_0}(u)-g_0'(u)|=O_P(b_r)$.
For fixed $M<\infty$, let
$\mathcal N_{r,M}=\{\bg:\|\bg-\bg_0\|_2\leq M/\sqrt r\}$.
Uniformly for $\bg\in\mathcal N_{r,M}$ and $\bx\in\Theta$,
\begin{equation}\label{eq:subsample-refit-derivatives}
\begin{split}
\nabla_{\bg}G_r(\bg,\bx)
&=g_0'(U)\bar\bx_{-1}+o_P(1),\\
\nabla_{\bg}D_r(\bg,\bx)
&=g_0''(U)\bar\bx_{-1}-g_0'(U)\bm\mu'(U)+o_P(1),
\end{split}
\end{equation}
where $U=u_{\bg_0}(\bx)$; both training and evaluation indices are
differentiated.
\\
\par
\noindent {\bf Proof.}
By Lemma 1, work with independent observations from $Q$; the common
factor $c_n$ cancels in local polynomial fits. Omit stars and write
$\omega_i=1/q(Z_i)$, $\mathbf V_i=\bx_{i,-1}$, and
$P_r^\omega A=r^{-1}\sum_i\omega_i A(Z_i)$.
For integrable $A$, $E_Q(\omega A)=E_PA$, including when $q$ depends on $Y$.

For $m=1,2$, let $\mathbf v_m(t)=(1,t,\ldots,t^m)^{\rmT}$,
let $\mathbf e_j$ select the coefficient of $t^j$, and define
\[
M_{m,\eta}(u)=E_P\left[
\mathbf v_m\{(U-u)/\eta\}\mathbf v_m\{(U-u)/\eta\}^{\rmT}
K_\eta(U-u)\right].
\]
Let $\widehat M_{m,\eta}$ be its weighted empirical analogue.
Conditions {\bf C1} and {\bf C4} give uniform eigenvalue bounds:
each rescaled window contains a one-sided interval on which $f$ and
$K$ are bounded below, and a nonzero polynomial has positive squared
integral there. This includes points within $O(r^{-1/2})$ of the
support, since $r^{-1/2}/\eta\to0$.

The kernel moments and their first two parameter derivatives have
second moments of orders $\eta^{-1}$, $\eta^{-3}$ and $\eta^{-5}$.
Bernstein's inequality on a polynomial-size grid, {\bf C3}, and
{\bf C4} give, for derivative order $j=0,1,2$, a uniform stochastic
bound of order $\{\log r/(r\eta^{2j+1})\}^{1/2}$.
The linear Bernstein terms are negligible by {\bf C5}. In particular,
\[
\sup_u\|\widehat M_{m,\eta}(u)-M_{m,\eta}(u)\|
=O_P\{(\log r/(r\eta))^{1/2}\},
\]
so the empirical matrices are uniformly invertible with probability
approaching one.

Define the equivalent kernels
$L_h(u,v)=\allowbreak\mathbf e_0^{\rmT}M_{1,h}(u)^{-1}
\allowbreak\mathbf v_1\{(v-u)/h\}\allowbreak K_h(v-u)$ and
$J_{h_1}(u,v)=\allowbreak h_1^{-1}\mathbf e_1^{\rmT}M_{2,h_1}(u)^{-1}
\allowbreak\mathbf v_2\{(v-u)/h_1\}\allowbreak K_{h_1}(v-u)$.
Expanding the empirical inverse matrices yields
\begin{equation}\label{eq:weighted-smoother-expansion}
\begin{split}
\tilde g_{\bg_0}(u)-g_0(u)
&=B_h(u)+\frac1r\sum_{j=1}^r
\omega_j\varepsilon_jL_h(u,U_j)+R_{g,r}(u),\\
\tilde g'_{\bg_0}(u)-g_0'(u)
&=B_{1,h_1}(u)+\frac1r\sum_{j=1}^r
\omega_j\varepsilon_jJ_{h_1}(u,U_j)+R_{d,r}(u).
\end{split}
\end{equation}
Polynomial reproduction and Taylor expansion give, including at endpoints,
\[
\begin{split}
\|B_h\|_\infty&=O(h^2),\qquad
\|B_{1,h_1}\|_\infty=O(h_1^2),\\
\|R_{g,r}\|_\infty
&=O_P\left\{h^2\sqrt{\frac{\log r}{rh}}+\frac{\log r}{rh}\right\},\\
\|R_{d,r}\|_\infty
&=O_P\left\{h_1^2\sqrt{\frac{\log r}{rh_1}}+\frac{\log r}{rh_1^2}\right\}.
\end{split}
\]
The first remainder terms are fluctuations of the unreproduced signal;
the second are products of inverse-matrix and error-moment fluctuations.
These joint weighted-moment bounds imply the rates $a_r,b_r$.

For the derivatives, put $\boldsymbol\delta=\bg-\bg_0$ and
$T_i=U_i+\mathbf V_i^{\rmT}\boldsymbol\delta$. Expanding
\[
g_0(U_i)=g_0(T_i)-g_0'(T_i)\mathbf V_i^{\rmT}\boldsymbol\delta
+O(\|\boldsymbol\delta\|_2^2)
\]
and differentiating at $u_{\bg}(\bx)$ gives
$g_0'(U)\bx_{-1}$ and $-g_0'(U)\bm\mu(U)$ for the intercept.
The corresponding slope terms are $g_0''(U)\bx_{-1}$ and
$-\{g_0'\bm\mu\}'(U)$. The deterministic errors have orders
$h+\|\boldsymbol\delta\|_2/h$ and
$h_1+\|\boldsymbol\delta\|_2/h_1^2$; the stochastic errors have orders
$\{\log r/(rh^3)\}^{1/2}$ and $\{\log r/(rh_1^5)\}^{1/2}$.
All vanish uniformly on $\mathcal N_{r,M}$ by {\bf C5}, proving
\eqref{eq:subsample-refit-derivatives}. One-sided local fits of
$\bm\mu,\bm\mu'$ give the same conclusion at the endpoints.
The bounded parameter gradients also imply uniform consistency of
$G_r,D_r$ on $\mathcal N_{r,M}$.
\\
\par
\medskip\noindent {\bf Proof of Theorem 3.1. }
Use the independent $Q$-sample and notation of Lemmas 1--2.
The actual weights multiply the loss by $c_n\xrightarrow{P}1$;
replacing $\lambda$ by $\lambda/c_n$ preserves both penalty conditions.
We retain the notation $\lambda$ for this effective penalty and work
under the unconditional joint law of the data and subsampling.

Set $F_r(\bg)=P_r^\omega[D_r(\bg,\bx)\mathbf V
\{Y-G_r(\bg,\bx)\}]$, where $\mathbf V=\bx_{-1}$, and write
$\delta g_i=G_r(\bg_0,\bx_i)-g_0(U_i)$ and
$\delta d_i=D_r(\bg_0,\bx_i)-g_0'(U_i)$. Then
\begin{equation}\label{eq:subsample-score-decomposition}
\begin{split}
F_r(\bg_0)
={}P_r^\omega\{\varepsilon g_0'(U)\mathbf V\}
-P_r^\omega\{g_0'(U)\mathbf V\,\delta g\}
+P_r^\omega\{\varepsilon\mathbf V\,\delta d\}
-P_r^\omega\{\mathbf V\,\delta g\,\delta d\}.
\end{split}
\end{equation}
The last term is $O_P(a_rb_r)=o_P(r^{-1/2})$ by Lemma 2 and {\bf C5}.

For the second term, the bias is $O_P(h^2)=o_P(r^{-1/2})$, and
\[
\sqrt r\,\|R_{g,r}\|_\infty
=O_P\{h^{3/2}\sqrt{\log r}+\log r/(\sqrt r\,h)\}=o_P(1).
\]
The remaining double sum has kernel
$\omega_i g_0'(U_i)\mathbf V_i\omega_j\varepsilon_jL_h(U_i,U_j)$.
For $i\ne j$, its conditional expectations given $Z_i$ and $Z_j$
are respectively zero and $\omega_j\varepsilon_jt_h(U_j)$, where
$t_h(v)=E_P\{g_0'(U)\bm\mu(U)L_h(U,v)\}$.
Since $\int L_h(u,v)^2\,dv=O(h^{-1})$ and
$|L_h(u,u)|\leq C/h$, the degenerate off-diagonal and diagonal
contributions have orders $O_P(r^{-1}h^{-1/2})$ and
$O_P(r^{-1}h^{-1})$, both $o_P(r^{-1/2})$.
The projection is $(1-r^{-1})P_r^\omega\{\varepsilon t_h(U)\}$.
The approximate-identity property gives
$t_h(u)\to g_0'(u)\bm\mu(u)$ in the interior; the kernel envelope
and moment-matrix bounds give uniform boundedness, including near endpoints.
Thus dominated convergence and $E_Q(\omega\varepsilon\mid U)=0$ yield
\[
P_r^\omega\{g_0'(U)\mathbf V\,\delta g\}
=P_r^\omega\{\varepsilon g_0'(U)\bm\mu(U)\}+o_P(r^{-1/2}).
\]

For the third term, the slope bias has zero weighted expectation
against $\varepsilon\mathbf V$ and contributes $O_P(h_1^2/\sqrt r)$.
Also,
\[
\sqrt r\,\|R_{d,r}\|_\infty
=O_P\{h_1^{3/2}\sqrt{\log r}+\log r/(\sqrt r\,h_1^2)\}=o_P(1).
\]
Here {\bf C5} implies $h_1^2\sqrt{\log r/h}\to0$ and
$h=o(r^{-1/4})$, which also make the first term vanish.
The stochastic kernel
$\omega_i\varepsilon_i\mathbf V_i\omega_j\varepsilon_jJ_{h_1}(U_i,U_j)$
has both conditional expectations zero for $i\ne j$, since
$E_Q(\omega\varepsilon\mid U)=0$ and
$E_Q(\omega\varepsilon\mathbf V\mid U)=\bm0$.
The bounds $\int J_{h_1}(u,v)^2\,dv=O(h_1^{-3})$ and
$|J_{h_1}(u,u)|\leq C/h_1^2$ give respective off-diagonal and
diagonal orders $O_P(r^{-1}h_1^{-3/2})$ and
$O_P(r^{-1}h_1^{-2})$, both $o_P(r^{-1/2})$ by {\bf C5}.
Hence $P_r^\omega(\varepsilon\mathbf V\,\delta d)=o_P(r^{-1/2})$.
Substituting into \eqref{eq:subsample-score-decomposition} gives
\begin{equation}\label{eq:subsample-centered-score}
\sqrt r\,F_r(\bg_0)
=\frac1{\sqrt r}\sum_{i=1}^r
\omega_i\varepsilon_i g_0'(U_i)\bar\bx_{i,-1}+o_P(1)
\equiv Z_r+o_P(1).
\end{equation}
The independent summands defining $Z_r$ have mean zero and covariance
\[
E_Q\{\omega^2\varepsilon^2g_0'(U)^2
\bar\bx_{-1}\bar\bx_{-1}^{\rmT}\}=\bS.
\]
The moment assumptions therefore give $Z_r\xrightarrow{L}N(\bm0,\bS)$.

Differentiating $F_r$ yields
\[
\dot F_r(\bg)=P_r^\omega\left[\mathbf V
\{(Y-G_r)\nabla_{\bg}D_r^{\rmT}
-D_r\nabla_{\bg}G_r^{\rmT}\}\right].
\]
By Lemma 2, the first term is uniformly $o_P(1)$: its limiting
summand has zero expectation, and the replacement error is
$o_P(1)P_r^\omega(1+|\varepsilon|)=o_P(1)$.
The second converges uniformly to
$-E_P\{g_0'(U)^2\mathbf V\bar\bx_{-1}^{\rmT}\}=-\bSigma$.
Taylor expansion therefore gives, uniformly on $\mathcal N_{r,M}$,
\begin{equation}\label{eq:subsample-local-score}
\sqrt r\,F_r(\bg)
=Z_r-\bSigma\sqrt r(\bg-\bg_0)+o_P(1).
\end{equation}

Define $H_r(\bg)=P_r^\omega\{D_r(\bg,\bx)^2
\mathbf V\mathbf V^{\rmT}\}$. Lemma 2 gives uniform convergence to
$H=E_P\{g_0'(U)^2\mathbf V\mathbf V^{\rmT}\}$, with
$H-\bSigma=E_P\{g_0'(U)^2\bm\mu(U)\bm\mu(U)^{\rmT}\}$
positive semidefinite. Thus $H$ is positive definite and the frozen
quadratic criteria are strictly convex with probability approaching one.

Constrain the new inactive coordinates to zero and put
$\mathbf a_\Lambda=(v_j\operatorname{sgn}(\gamma_{0,j}))_{j\in\Lambda}$.
The candidate restricted update is
\begin{equation}\label{eq:subsample-active-update}
\begin{split}
T_{r,\Lambda}(\bg)
=\bg_\Lambda+H_{r,\Lambda\Lambda}(\bg)^{-1}
\left\{F_{r,\Lambda}(\bg)
+H_{r,\Lambda\Lambda^c}(\bg)\bg_{\Lambda^c}
-\frac{\lambda}{2r}\mathbf a_\Lambda\right\},
\end{split}
\end{equation}
with $T_{r,\Lambda^c}(\bg)=\bm0$. By
\eqref{eq:subsample-local-score} and the condition on $s_1$,
$T_r(\bg)-\bg_0=O_P(r^{-1/2})$ uniformly on each $\mathcal N_{r,M}$,
so its active signs are correct with high probability.
The unscaled smooth-loss gradient at this update is
$-2r\{F_r(\bg)-H_r(\bg)(T_r(\bg)-\bg)\}=O_P(\sqrt r)$.
Since $\lambda s_2/\sqrt r\xrightarrow{P}\infty$, the inactive
Karush--Kuhn--Tucker inequalities hold strictly. Thus $T_r$ is the
unique full minimizer and sets every inactive coordinate to zero.

On the active subspace, Lemma 2 bounds the derivatives of $H_r$.
In differentiating \eqref{eq:subsample-active-update}, the
$H_r^{-1}$ derivative is multiplied by an $O_P(r^{-1/2})$ term;
hence $\nabla T_{r,\Lambda}$ converges uniformly to
$I-H_{\Lambda\Lambda}^{-1}\bSigma_{\Lambda\Lambda}$.
In the $H_{\Lambda\Lambda}$ norm, its contraction factor is the
largest eigenvalue of
$I-H_{\Lambda\Lambda}^{-1/2}\bSigma_{\Lambda\Lambda}
H_{\Lambda\Lambda}^{-1/2}$, which lies in $[0,1)$.
Fix $\rho\in(0,1)$ above this eigenvalue.

The initial scaled error, the first update's scaled error, and
$\sqrt r\|T_{r,\Lambda}(\bg_0)-\bg_{0,\Lambda}\|_{H_{\Lambda\Lambda}}$ are tight.
For any $\epsilon>0$, choose a fixed active-ball radius $M$ in the
$H_{\Lambda\Lambda}$ norm so that, with probability at least
$1-\epsilon+o(1)$, the first update lies in the ball and the last
quantity is at most $(1-\rho)M$. Norm equivalence and the uniform
derivative bound make $T_r$ a self-map and a contraction on this ball.
The contraction theorem gives a unique local limit $\bbg$ with
$\|\bbg-\bg_0\|_2=O_P(r^{-1/2})$. Since $\epsilon$ is arbitrary,
the convergence probability tends to one. The inactive KKT
inequalities and the separation of active coefficients from zero
give $\Pr\{\operatorname{supp}(\bbg)=\Lambda\}\to1$, proving (i).

At the fixed point,
$F_{r,\Lambda}(\bbg)=\lambda\mathbf a_\Lambda/(2r)=o_P(r^{-1/2})$.
Selection consistency, tightness, and \eqref{eq:subsample-local-score} give
\begin{equation}\label{eq:subsample-oracle-expansion}
\sqrt r(\bbg_\Lambda-\bg_{0,\Lambda})
=\bSigma_{\Lambda\Lambda}^{-1}
\frac1{\sqrt r}\sum_{i=1}^r
\omega_i\varepsilon_i g_0'(U_i)\bar\bx_{i,-1,\Lambda}
+o_P(1).
\end{equation}
The central limit theorem for $Z_r$ and Slutsky's theorem prove (ii).

For (iii), fix $u_0=u_{\bg_0}(\bx)\in(a,b)$. Symmetry, Taylor
expansion and {\bf C5} give
\[
B_h(u_0)=\mu_2g_0''(u_0)h^2/2+o(h^2),
\qquad \sqrt{rh}\,B_h(u_0)=o(1).
\]
The limit $M_{1,h}(u_0)\to f(u_0)\operatorname{diag}(1,\mu_2)$ and
a second-moment bound allow replacing $L_h(u_0,U_i)$ by
$K_h(U_i-u_0)/f(u_0)$ in the error sum, with error $o_P((rh)^{-1/2})$.
Lemma 2 also gives $\sqrt{rh}\,R_{g,r}(u_0)=o_P(1)$, so
\begin{equation}\label{eq:subsample-link-expansion}
\begin{split}
\tilde g_{\bg_0}(u_0)-g_0(u_0)
=\frac1{rf(u_0)}\sum_{i=1}^r
\omega_i\varepsilon_iK_h(U_i-u_0)
+o_P\bigl((rh)^{-1/2}\bigr).
\end{split}
\end{equation}
The summands are centered and, by {\bf C6},
\[
hE_Q\{\omega^2\varepsilon^2K_h(U-u_0)^2\}
=hE_P\{\varepsilon^2K_h(U-u_0)^2/q(Z)\}
\to f(u_0)\tau_\pi^2(u_0)R(K).
\]
Their fourth moment is $O(h^{-3})$ by {\bf C3}, giving Lyapunov
ratio $O((rh)^{-1})=o(1)$ and the stated normal limit at $\bg_0$.
Finally, Lemma 2 and the mean value formula give
\[
\sqrt{rh}\{G_r(\bbg,\bx)-G_r(\bg_0,\bx)\}
=O_P(\sqrt h)=o_P(1),
\]
including changes in both training and evaluation indices.
Slutsky's theorem proves (iii). Lemma 1 and $c_n\to1$ transfer
all conclusions to the actual weighted subsample.
\\
\par
\medskip\noindent {\bf Proof of Proposition 3.2. }
Write $\mathbf v=\bar\bx_{-1,\Lambda}$,
$\boldsymbol\psi=\varepsilon g_0'(U)\mathbf v$, and
$\bS_{\Lambda\Lambda}(q)=E(\boldsymbol\psi\boldsymbol\psi^{\rmT}/q)$.
Set $a_A=|\varepsilon g_0'(U)|\cdot\|\bSigma_{\Lambda\Lambda}^{-1}\mathbf v\|_2$,
$a_L=|\varepsilon g_0'(U)|\cdot\|\mathbf v\|_2$, and
$m_D=E(a_D)\in(0,\infty)$, $D\in\{A,L\}$.
The two trace criteria are $E(a_D^2/q)$.
Since $E(q)=1$, Cauchy--Schwarz gives
\[
m_D^2=\{E[(a_D/\sqrt q)\sqrt q]\}^2
\leq E(a_D^2/q)E(q)=E(a_D^2/q),
\]
with equality exactly when $q=a_D/m_D$ almost surely.
Thus the ideal functions are $a_D/(nm_D)$, as in
\eqref{piA}--\eqref{piL}, and the minimum traces are $m_D^2$.
\\
\par
\medskip\noindent {\bf Proof of Theorem 3.3. }
Fix $D$, $\rho$ and $\tau$, and write $q=q_{D,\rho,\tau}$,
$b=\min(a_D,\tau)$ and $m_b=E(b)$. Let $\mathcal P_0$ denote the
$\sigma$-field generated by the pilot indices and the pilot
observations.

{\it Step 1: the pilot.} The uniform pilot has unit inverse-probability
weights. Its indices are distinct with probability $1-O(r_0^2/n)$, and
the observations at distinct indices are i.i.d.\ from $P$ given those
indices. Let
$\boldsymbol\xi=\varepsilon^2g_0'(U)^2\bar\bx_{-1}\bar\bx_{-1}^{\rm T}$.
Since $q\geq\rho$ and $E_P(q)=1$,
$\bS(1)=E_P(\boldsymbol\xi)\succeq\rho\,\bS(q)\succ0$.
The arguments in Lemmas 1 and 2 and in the proof of Theorem 3.1 through
\eqref{eq:subsample-oracle-expansion} use the sampling and covariance
requirements of {\bf C6}. Continuity and positivity of $\tau_\pi^2$
are used only for the link-function limit in part (iii). Thus the pilot
bandwidth, initialization and penalty conditions give
$\|\tbg^0-\bg_0\|_2=O_P(r_0^{-1/2})$ and
$\Pr(\hat\Lambda=\Lambda)\to1$. The uniform smoother estimates in
Lemma 2 then give consistency of $\hgf^0$ and $\hgf^{0\prime}$ at the
pilot indices $\bx^\top\tbg^0_1$, uniformly over $\bx\in\Theta$.

For $\hat{\bm\mu}^0$, let $h_0$ be the pilot local-linear bandwidth,
$\mathbf V_k^0=\bx_{k,-1}^0$ and $U_k^0=\bx_k^{0\top}\bg_{0,1}$.
At the true index, $\mathbf V_k^0-\bm\mu(U_k^0)$ is bounded and has
conditional mean zero given $U_k^0$. The local-linear moment bounds
and uniform invertibility used in Lemma 2 therefore give a uniform
error of order $O_P\{h_0^2+\sqrt{\log r_0/(r_0h_0)}\}$ on $[a,b]$.
To control refitting at a perturbed index, set
$k_{\ell,h_0}(t)=(t/h_0)^\ell K(t/h_0)/h_0$ for $\ell=0,1,2$.
For $\|\boldsymbol\delta\|_2\leq M/\sqrt{r_0}$, replacing $\bg_0$ by
$\bg_0+\boldsymbol\delta$ shifts the kernel argument
$t=U_k^0-U$ by $w=(\mathbf V_k^0-\bx_{-1})^{\rm T}\boldsymbol\delta$.
By {\bf C1} and {\bf C5}, $|w|/h_0=o(1)$ uniformly. The mean value
theorem and {\bf C4} give
\[
|k_{\ell,h_0}(t+w)-k_{\ell,h_0}(t)|
\leq C\|\boldsymbol\delta\|_2 h_0^{-2}\exp\{-c(t/h_0)^2\}.
\]
The empirical mean of the exponential envelope is $O_P(h_0)$
uniformly in $U\in[a,b]$, by the bounded density and the same
order-zero kernel moment bound as in Lemma 2. Since the responses
$\mathbf V_k^0$ are bounded, both the rescaled design matrix and
the response moments change by $O_P(r_0^{-1/2}/h_0)=o_P(1)$ uniformly.
Uniform invertibility and the pilot rate now give
$\sup_{\bx\in\Theta}\|\hat{\bm\mu}^0(\bx^\top\tbg^0_1)-\bm\mu(U)\|_2=o_P(1)$.
Since
$\sup_{\bx\in\Theta}|\bx^\top\tbg^0_1-\bx^\top\bg_{0,1}|=O_P(r_0^{-1/2})$
by {\bf C1}, it follows that
\[
\eta_{r_0}=\sup_{\bx\in\Theta}\Bigl[|\hgf^0(\bx^\top\tbg^0_1)-g_0(U)|
+|\hgf^{0\prime}(\bx^\top\tbg^0_1)-g_0'(U)|
+\|\hat{\bm\mu}^0(\bx^\top\tbg^0_1)-\bm\mu(U)\|_2\Bigr]=o_P(1),
\]
where $U=\bx^\top\bg_{0,1}$. Together with the law of large numbers,
this also gives
$\hat\bSigma_{\hat\Lambda\hat\Lambda}\xrightarrow{P}\bSigma_{\Lambda\Lambda}$
on $\{\hat\Lambda=\Lambda\}$.

{\it Step 2: the estimated sampling function.} Write $\hat a_D(Z)$ for
the score in \eqref{piLt} or \eqref{piAt} evaluated at a generic
$Z=(\bx,Y)$, with residual $\hat\varepsilon=Y-\hgf^0(\bx^\top\tbg^0_1)$.
On $\{\hat\Lambda=\Lambda\}$, $|\hat\varepsilon-\varepsilon|\leq\eta_{r_0}$,
and the remaining factors of $\hat a_D$ converge to those of $a_D$
uniformly in $\bx\in\Theta$. Since these factors are bounded,
\[
|\hat a_D(Z)-a_D(Z)|\leq\zeta_{r_0}(1+|\varepsilon|)\qquad\text{for all }Z,
\]
where $\zeta_{r_0}=o_P(1)$ does not depend on $Z$. Because
$t\mapsto\min(t,\tau)$ is $1$-Lipschitz and bounded by $\tau$,
$|\min(\hat a_D,\tau)-b|\leq\min\{\zeta_{r_0}(1+|\varepsilon|),\tau\}$.
The pilot observations form a uniform random subsample of the full
data, so the law of large numbers and this bound give
$\hat m_D\xrightarrow{P}m_b>0$. Consequently, with probability
approaching one, $\hat q_D$ takes values in
$[\rho,\rho+2(1-\rho)\tau/m_b]$, and
\begin{equation}\label{qdiff}
|\hat q_D(Z)-q(Z)|\leq C\left[\min\{\zeta_{r_0}(1+|\varepsilon|),\tau\}+|\hat m_D-m_b|\right]
\qquad\text{for all }Z.
\end{equation}

{\it Step 3: the second step, conditionally on the pilot.} On the
pilot event from Step 2 where $\rho\leq\hat q_D\leq C_0$ for a fixed
$C_0$, let $I_0$ be the set of distinct pilot indices and let
$N=n-|I_0|$. Given $\mathcal P_0$, the $N$ observations outside $I_0$
are independent with distribution $P$. For each actual second-step
draw, keep its index if it is outside $I_0$. If it is in $I_0$,
replace it by an independent draw from
\[
\pi_i^{(-0)}
=\frac{\hat q_D(Z_i)}{\sum_{j\notin I_0}\hat q_D(Z_j)},
\qquad i\notin I_0.
\]
Given the full data and the pilot, the resulting comparison draws
are independent with probabilities $\pi_i^{(-0)}$. Indeed, the original
probability of drawing a particular $i\notin I_0$ is
$(1-\sum_{j\in I_0}\hat\pi_j^D)\pi_i^{(-0)}$, and the replacement
contributes the remaining probability. The conditional probability
of changing any draw is at most
$r\sum_{i\in I_0}\hat\pi_i^D\leq (C_0/\rho)rr_0/n$.

Define $m_q=E_P\{\hat q_D(Z)\}$ with the pilot held fixed and set
$q^\circ=\hat q_D/m_q$. The rejection coupling in Lemma 1, applied to
the comparison draws given $\mathcal P_0$, couples them with $r$
i.i.d.\ observations $Z_k^\circ$ from $dQ^\circ=q^\circ\,dP$.
The probability of a discrepancy is $O(r^2/N)$ uniformly on the pilot
event, since $q^\circ$ is bounded between $\rho/C_0$ and $C_0/\rho$.
Thus the actual sequence agrees with the coupled sequence with
conditional probability at least $1-O(rr_0/n+r^2/N)=1-o(1)$
on a pilot event whose probability tends to one.

Write $c_n^D=n^{-1}\sum_{i=1}^n\hat q_D(Z_i)$ and
$\omega^\circ(Z)=1/q^\circ(Z)$. The actual inverse-probability weights
satisfy
\[
(n\hat\pi_i^D)^{-1}=(c_n^D/m_q)\omega^\circ(Z_i).
\]
The conditional law of large numbers for the nonpilot observations and
$|I_0|/n\to0$ give $c_n^D/m_q\xrightarrow{P}1$. This common factor
cancels in the smoothers and rescales the penalty to $\lambda m_q/c_n^D$,
which preserves the assumed penalty conditions.

On the coupled sample, for each integrable $A$,
$E_{Q^\circ}(\omega^\circ A)=E_P A$, and for $k\geq2$,
$E_{Q^\circ}|\omega^\circ A|^k\leq(C_0/\rho)^{k-1}E_P|A|^k$.
Thus the population moments in Lemma 2 and in the coefficient proof
of Theorem 3.1 are the same as before, and the stochastic moment bounds
there are uniform on the pilot event. The initialization obeys
$\sqrt r\|\hbg^0-\bg_0\|_2=O_P\{(r/r_0)^{1/2}\}=O_P(1)$.
Using the coefficient arguments through
\eqref{eq:subsample-oracle-expansion}, the coupling and the penalty
rescaling give $\Pr\{\operatorname{supp}(\bbg^D)=\Lambda\}\to1$ and
\[
\sqrt r(\bbg^D_\Lambda-\bg_{0,\Lambda})
=\bSigma_{\Lambda\Lambda}^{-1}W_r+o_P(1),\qquad
W_r=\frac1{\sqrt r}\sum_{k=1}^r
 \omega^\circ(Z_k^\circ)\boldsymbol\psi_\Lambda(Z_k^\circ),
\]
under the joint law, where
$\boldsymbol\psi_\Lambda(Z)=\varepsilon g_0'(U)\bar\bx_{-1,\Lambda}$.
The summands of $W_r$ before scaling are i.i.d.\ given $\mathcal P_0$,
with mean zero and covariance $\bS_{\Lambda\Lambda}(\hat q_D)$, where
\[
\bS(\hat q_D)=m_q\,E_P\left\{\frac{\boldsymbol\xi}{\hat q_D(Z)}\right\}.
\]

{\it Step 4: the limit.} Since $\hat q_D,q\geq\rho$ and $E_P(q)=1$,
\[
\bS(\hat q_D)-\bS(q)=\{E_P(\hat q_D-q)\}E_P\left(\frac{\boldsymbol\xi}{\hat q_D}\right)
+E_P\left\{\frac{\boldsymbol\xi(q-\hat q_D)}{q\hat q_D}\right\},
\]
so that, by \eqref{qdiff},
\[
\|\bS(\hat q_D)-\bS(q)\|\leq C\,E_P\left[(1+\|\boldsymbol\xi\|)
\left(\min\{\zeta_{r_0}(1+|\varepsilon|),\tau\}+|\hat m_D-m_b|\right)\right].
\]
By {\bf C1}--{\bf C3}, $E_P\{(1+\|\boldsymbol\xi\|)(1+|\varepsilon|)\}$
is finite. The bound is therefore
$O_P(\zeta_{r_0}+|\hat m_D-m_b|)=o_P(1)$, so
$\bS(\hat q_D)\xrightarrow{P}\bS(q)$. On the pilot event, the summands
before scaling in $W_r$ have uniformly bounded conditional third
absolute moments by {\bf C3} and the bounds on $q^\circ$. For each fixed
$t\in\mathbb R^{|\Lambda|}$, the conditional characteristic function is
\[
E\{\exp(\mathrm{i}t^{\rm T} W_r)\mid\mathcal P_0\}
=\left\{1-\frac{t^{\rm T}\bS_{\Lambda\Lambda}(\hat q_D)t}{2r}
       +O(r^{-3/2})\right\}^{r}.
\]
It converges in probability to
$\exp\{-t^{\rm T}\bS_{\Lambda\Lambda}(q)t/2\}$. Taking expectations and
using the expansion in Step 3 and Slutsky's theorem proves part (ii).
Part (i) follows from the selection results in Steps 1 and 3.

 \bibliography{ref}

\begin{thebibliography}{42}
\providecommand{\natexlab}[1]{#1}
\providecommand{\url}[1]{\texttt{#1}}
\expandafter\ifx\csname urlstyle\endcsname\relax
  \providecommand{\doi}[1]{doi: #1}\else
  \providecommand{\doi}{doi: \begingroup \urlstyle{rm}\Url}\fi

\bibitem[Ai et~al.(2021)Ai, Yu, Zhang, and Wang]{Yu2021}
Mingyao Ai, Jun Yu, Huiming Zhang, and HaiYing Wang.
\newblock Optimal subsampling algorithms for big data regressions.
\newblock \emph{Statistica Sinica}, 31\penalty0 (2):\penalty0 749--772, 2021.
\newblock \doi{10.5705/ss.202018.0439}.

\bibitem[Capanu et~al.(2025)Capanu, Giurcanu, Begg, and G\"{o}nen]{Capanu2025}
Marinela Capanu, Mihai Giurcanu, Colin~B Begg, and Mithat G\"{o}nen.
\newblock Two-stage subsampling variable selection for sparse high-dimensional
  generalized linear models.
\newblock \emph{Statistical Methods in Medical Research}, 34\penalty0
  (7):\penalty0 1504--1521, 2025.
\newblock \doi{10.1177/09622802251343597}.

\bibitem[Carroll et~al.(1997)Carroll, Fan, Gijbels, and Wand]{Carroll1997}
R.~J. Carroll, Jianqing Fan, Ir{\`e}ne Gijbels, and M.~P. Wand.
\newblock Generalized partially linear single-index models.
\newblock \emph{Journal of the American Statistical Association}, 92\penalty0
  (438):\penalty0 477--489, 1997.
\newblock \doi{10.1080/01621459.1997.10474001}.

\bibitem[Chasiotis et~al.(2024)Chasiotis, Wang, and Karlis]{Chasiotis2024}
Vasilis Chasiotis, Lin Wang, and Dimitris Karlis.
\newblock Efficient subsampling for high-dimensional data, 2024.
\newblock arXiv preprint arXiv:2411.06298.

\bibitem[Chen et~al.(2024)Chen, Dette, and Yu]{ChenDetteYu2024}
Haolin Chen, Holger Dette, and Jun Yu.
\newblock Multi-resolution subsampling for large-scale linear classification,
  2024.
\newblock URL \url{https://arxiv.org/abs/2407.05691v1}.
\newblock arXiv preprint arXiv:2407.05691v1.

\bibitem[Drineas et~al.(2006)Drineas, Mahoney, and Muthukrishnan]{Drineas2006}
Petros Drineas, Michael~W. Mahoney, and S.~Muthukrishnan.
\newblock Sampling algorithms for $l_2$ regression and applications.
\newblock In \emph{Proceedings of the Seventeenth Annual ACM-SIAM Symposium on
  Discrete Algorithms}, SODA '06, pages 1127--1136, USA, 2006. Society for
  Industrial and Applied Mathematics.
\newblock \doi{10.1145/1109557.1109682}.

\bibitem[Drineas et~al.(2011)Drineas, Mahoney, Muthukrishnan, and
  Sarl{\'o}s]{Drineas2011}
Petros Drineas, Michael~W. Mahoney, S.~Muthukrishnan, and Tam{\'a}s Sarl{\'o}s.
\newblock Faster least squares approximation.
\newblock \emph{Numerische Mathematik}, 117:\penalty0 219--249, 2011.
\newblock \doi{10.1007/s00211-010-0331-6}.

\bibitem[Fan and Gijbels(1996)]{Fan1996}
Jianqing Fan and Irene Gijbels.
\newblock \emph{Local Polynomial Modelling and Its Applications}, volume~66 of
  \emph{Monographs on Statistics and Applied Probability}.
\newblock Chapman \& Hall, London, 1996.

\bibitem[Han et~al.(2024)Han, Xie, Liu, Sun, Huang, Jiang, and Kong]{r10}
Dongxiao Han, Jinhan Xie, Jin Liu, Liuquan Sun, Jian Huang, Bei Jiang, and
  Linglong Kong.
\newblock Inference on high-dimensional single-index models with streaming
  data.
\newblock \emph{Journal of Machine Learning Research}, 25\penalty0
  (337):\penalty0 1--68, 2024.

\bibitem[Ichimura(1993)]{Ichimura1993}
Hidehiko Ichimura.
\newblock Semiparametric least squares (sls) and weighted sls estimation of
  single index models.
\newblock \emph{Journal of Econometrics}, 58:\penalty0 71--120, 1993.
\newblock \doi{10.1016/0304-4076(93)90114-K}.

\bibitem[Jia et~al.(2026)Jia, Yuan, Zhao, and Zhu]{Jia2026}
Xinru Jia, Weixuan Yuan, Xingqiu Zhao, and Xuehu Zhu.
\newblock Optimal subsampling for estimation of dimension reduction directions.
\newblock \emph{Scandinavian Journal of Statistics}, 53\penalty0 (1):\penalty0
  575--611, 2026.
\newblock \doi{10.1111/sjos.70052}.

\bibitem[Jiang and Peng(2023)]{Jiang2023}
Rong Jiang and Yexun Peng.
\newblock A short note on fitting a single-index model with massive data.
\newblock \emph{Statistical Theory and Related Fields}, 7:\penalty0 49--60,
  2023.
\newblock \doi{10.1080/24754269.2022.2135807}.

\bibitem[Jiang and Yu(2020)]{JiangYu2020}
Rong Jiang and Keming Yu.
\newblock Single-index composite quantile regression for massive data.
\newblock \emph{Journal of Multivariate Analysis}, 180:\penalty0 104669, 2020.
\newblock \doi{10.1016/j.jmva.2020.104669}.

\bibitem[Jiang and Yu(2023)]{JiangYu2023}
Rong Jiang and Keming Yu.
\newblock No-crossing single-index quantile regression curve estimation.
\newblock \emph{Journal of Business \& Economic Statistics}, 41:\penalty0
  309--320, 2023.
\newblock \doi{10.1080/07350015.2021.2013245}.

\bibitem[Ju et~al.(2025)Ju, Liu, Wang, and Zhao]{Ju2025}
Jiangshan Ju, Min-Qian Liu, Mingqiu Wang, and Shengli Zhao.
\newblock Subsampling for big data linear models with measurement errors.
\newblock \emph{Statistics and Computing}, 35:\penalty0 136, 2025.
\newblock \doi{10.1007/s11222-025-10670-2}.

\bibitem[Li and Niu(2024)]{Li2024}
Hanyu Li and Chengmei Niu.
\newblock Optimal subsampling for high-dimensional ridge regression.
\newblock \emph{Knowledge-Based Systems}, 286:\penalty0 111426, 2024.
\newblock \doi{10.1016/j.knosys.2024.111426}.

\bibitem[Li et~al.(2024)Li, Zhang, and Meng]{LiZhangMeng2024}
Mengyu Li, Jingyi Zhang, and Cheng Meng.
\newblock Nonparametric additive models for billion observations.
\newblock \emph{Journal of Computational and Graphical Statistics}, 33\penalty0
  (4):\penalty0 1397--1412, 2024.
\newblock \doi{10.1080/10618600.2024.2319684}.

\bibitem[Li and Yang(2025)]{LiYang2025}
Na~Li and Jing Yang.
\newblock A fast divide-and-conquer strategy for single-index model with
  massive data.
\newblock \emph{Computational Statistics}, 40\penalty0 (5):\penalty0
  2367--2387, 2025.
\newblock \doi{10.1007/s00180-024-01562-6}.

\bibitem[Li et~al.(2025)Li, Liang, and Liang]{LiLiang2025}
Ximin Li, Haozhe Liang, and Hua Liang.
\newblock An efficient computation strategy for generalized single-index models
  and their variants by integrating with gam.
\newblock \emph{The American Statistician}, 79\penalty0 (3):\penalty0 302--310,
  2025.
\newblock \doi{10.1080/00031305.2025.2464854}.

\bibitem[Liu et~al.(2027)Liu, Xue, and Zhang]{Liu2026}
Qiang Liu, Liugen Xue, and Riquan Zhang.
\newblock Doubly robust and efficient estimation in a partially linear additive
  single-index model.
\newblock \emph{Journal of Statistical Planning and Inference}, 246:\penalty0
  106442, 2027.
\newblock \doi{10.1016/j.jspi.2026.106442}.

\bibitem[Ma et~al.(2015)Ma, Mahoney, and Yu]{Ma2015}
Ping Ma, Michael~W. Mahoney, and Bin Yu.
\newblock A statistical perspective on algorithmic leveraging.
\newblock \emph{Journal of Machine Learning Research}, 16\penalty0
  (27):\penalty0 861--911, 2015.

\bibitem[Peng and Huang(2011)]{Peng2011}
Heng Peng and Tao Huang.
\newblock Penalized least squares for single index models.
\newblock \emph{Journal of Statistical Planning and Inference}, 141\penalty0
  (4):\penalty0 1362--1379, 2011.
\newblock ISSN 0378-3758.
\newblock \doi{https://doi.org/10.1016/j.jspi.2010.10.003}.

\bibitem[Shan and Wang(2025)]{Shan2025}
Junhao Shan and Lei Wang.
\newblock Optimal response-free poisson subsampling for generalized linear
  models in increasing dimension.
\newblock \emph{Statistics and Computing}, 35:\penalty0 130, 2025.
\newblock \doi{10.1007/s11222-025-10660-4}.

\bibitem[Smithson et~al.(2024)Smithson, Li, and Peng]{Smithson2024}
Haixia Smithson, Fang Li, and Hanxiang Peng.
\newblock The {A}-optimal subsampling for big data penalized spline single
  index models, 2024.
\newblock URL \url{https://math.iupui.edu/~hanxpeng/subs-sim-0124.pdf}.
\newblock Preprint, April 11, 2024.

\bibitem[Wang and Ma(2021)]{Wang2020}
Haiying Wang and Yanyuan Ma.
\newblock Optimal subsampling for quantile regression in big data.
\newblock \emph{Biometrika}, 108\penalty0 (1):\penalty0 99--112, 2021.
\newblock \doi{10.1093/biomet/asaa043}.

\bibitem[Wang et~al.(2018)Wang, Zhu, and Ma]{Wang2018}
HaiYing Wang, Rong Zhu, and Ping Ma.
\newblock Optimal subsampling for large sample logistic regression.
\newblock \emph{Journal of the American Statistical Association}, 113\penalty0
  (522):\penalty0 829--844, 2018.
\newblock \doi{10.1080/01621459.2017.1292914}.

\bibitem[Wang et~al.(2010)Wang, Xue, Zhu, and Chong]{WangXue2010}
Jane-Ling Wang, Liugen Xue, Lixing Zhu, and Yun~Sam Chong.
\newblock Estimation for a partial-linear single-index model.
\newblock \emph{The Annals of Statistics}, 38:\penalty0 246--274, 2010.
\newblock \doi{10.1214/09-AOS712}.

\bibitem[Wang et~al.(2024)Wang, Wang, and Zhang]{WangWangZhang2024}
Jing Wang, HaiYing Wang, and Hao~Helen Zhang.
\newblock Scale-invariant optimal sampling for rare-events data and sparse
  models.
\newblock \emph{Advances in Neural Information Processing Systems},
  37:\penalty0 98384--98418, 2024.

\bibitem[Wang et~al.(2026)Wang, Wang, and Han]{Wang2026}
Mingqiu Wang, Xiuli Wang, and Yang Han.
\newblock Optimal subsampling for multiplicative linear measurement error
  models.
\newblock \emph{Science China Mathematics}, 2026.
\newblock \doi{10.1007/s11425-025-2535-9}.

\bibitem[Wang and Wu(2013)]{WangWu2013}
Qin Wang and Rongning Wu.
\newblock Shrinkage estimation of partially linear single-index models.
\newblock \emph{Statistics \& Probability Letters}, 83:\penalty0 2324--2331, 10
  2013.
\newblock \doi{10.1016/j.spl.2013.06.019}.

\bibitem[Wang and Yin(2008)]{WangYin2008}
Qin Wang and Xiangrong Yin.
\newblock A nonlinear multi-dimensional variable selection method for high
  dimensional data: Sparse {MAVE}.
\newblock \emph{Computational Statistics \& Data Analysis}, 52\penalty0
  (9):\penalty0 4512--4520, 2008.

\bibitem[Wu et~al.(2010)Wu, Yu, and Yu]{WuYu2010}
Tracy Wu, Keming Yu, and Yan Yu.
\newblock Single-index quantile regression.
\newblock \emph{Journal of Multivariate Analysis}, 101:\penalty0 1607--1621,
  2010.
\newblock \doi{10.1016/j.jmva.2010.02.003}.

\bibitem[Xia and H\"{a}rdle(2006)]{Xia2006}
Yingcun Xia and Wolfgang H\"{a}rdle.
\newblock Semi-parametric estimation of partially linear single-index models.
\newblock \emph{Journal of Multivariate Analysis}, 97\penalty0 (5):\penalty0
  1162--1184, 2006.
\newblock ISSN 0047-259X.
\newblock \doi{10.1016/j.jmva.2005.11.005}.

\bibitem[Xia et~al.(2002)Xia, Tong, Li, and Zhu]{Xia2002}
Yingcun Xia, Howell Tong, Wai Li, and Li-Xing Zhu.
\newblock An adaptive estimation of dimension reduction space.
\newblock \emph{Journal of the Royal Statistical Society: Series B (Statistical
  Methodology)}, 64:\penalty0 363--410, 2002.
\newblock \doi{10.1111/1467-9868.03411}.

\bibitem[Yu et~al.(2022)Yu, Wang, Ai, and Zhang]{Yu2022}
Jun Yu, HaiYing Wang, Mingyao Ai, and Huiming Zhang.
\newblock Optimal distributed subsampling for maximum quasi-likelihood
  estimators with massive data.
\newblock \emph{Journal of the American Statistical Association}, 117\penalty0
  (537):\penalty0 265--276, 2022.
\newblock \doi{10.1080/01621459.2020.1773832}.

\bibitem[Yu et~al.(2025{\natexlab{a}})Yu, Wang, and Ai]{YuWangAi2025}
Jun Yu, HaiYing Wang, and Mingyao Ai.
\newblock A subsampling strategy for aic-based model averaging with generalized
  linear models.
\newblock \emph{Technometrics}, 67\penalty0 (1):\penalty0 122--132,
  2025{\natexlab{a}}.
\newblock \doi{10.1080/00401706.2024.2407310}.

\bibitem[Yu et~al.(2025{\natexlab{b}})Yu, Ye, Ai, and Ma]{Yu2025}
Jun Yu, Zhiqiang Ye, Mingyao Ai, and Ping Ma.
\newblock Optimal subsampling for data streams with measurement constrained
  categorical responses.
\newblock \emph{Journal of Computational and Graphical Statistics}, 34\penalty0
  (3):\penalty0 994--1004, 2025{\natexlab{b}}.
\newblock \doi{10.1080/10618600.2024.2421990}.

\bibitem[Zeng et~al.(2012)Zeng, He, and Zhu]{ZengHe2012}
P.~Zeng, T.~He, and Y.~Zhu.
\newblock A lasso-type approach for estimation and variable selection in single
  index models.
\newblock \emph{Journal of Computational and Graphical Statistics},
  21:\penalty0 92--109, 4 2012.
\newblock \doi{10.1198/jcgs.2011.09156}.

\bibitem[Zhang et~al.(2024)Zhang, Wang, Zhang, and Wang]{ZhangWang2024}
Yi~Zhang, Lin Wang, Xiaoke Zhang, and Haiying Wang.
\newblock Independence-encouraging subsampling for nonparametric additive
  models.
\newblock \emph{Journal of Computational and Graphical Statistics}, 33\penalty0
  (4):\penalty0 1424--1433, 2024.
\newblock \doi{10.1080/10618600.2024.2326136}.

\bibitem[Zhu et~al.(2026)Zhu, Wang, and Sun]{Sun2026}
Jiaqing Zhu, Lin Wang, and Fasheng Sun.
\newblock Optimal subsampling for regression with mixed-type predictors.
\newblock \emph{Canadian Journal of Statistics}, page e70067, 2026.
\newblock \doi{10.1002/cjs.70067}.

\bibitem[Zhu and Xue(2006)]{Zhu2006}
Lixing Zhu and Liugen Xue.
\newblock Empirical likelihood confidence regions in a partially linear
  single-index model.
\newblock \emph{Journal of the Royal Statistical Society: Series B (Statistical
  Methodology)}, 68:\penalty0 549--570, 2006.
\newblock \doi{10.1111/j.1467-9868.2006.00556.x}.

\bibitem[Zou(2006)]{Zou2006}
Hui Zou.
\newblock The adaptive lasso and its oracle properties.
\newblock \emph{Journal of the American Statistical Association}, 101:\penalty0
  1418--1429, 2006.
\newblock \doi{10.1198/016214506000000735}.

\end{thebibliography}

\end{document}